\documentclass[letterpaper,final]{article} 

\usepackage[ccby]{aaai2027}  
\usepackage[hyphens]{url}  
\usepackage{graphicx} 
\usepackage{natbib}  
\usepackage{caption} 
\usepackage{float}
\usepackage{listings}
\DeclareCaptionStyle{ruled}{labelfont=normalfont,labelsep=colon,strut=off} 
\floatstyle{ruled}
\newfloat{listing}{tb}{lst}{}
\floatname{listing}{Listing}

\usepackage{booktabs}

\usepackage{stmaryrd}
\usepackage{amssymb}
\usepackage{xcolor}
\usepackage{mathtools}
\usepackage{booktabs}
\usepackage{amsthm}
\usepackage{tikz}
\usepackage{comment}
\usepackage{todonotes}
\usepackage{thmtools}
\usepackage{cleveref}
\usepackage{xspace}
\usepackage{bm}
\usepackage{enumerate} 
\newtheorem{theorem}{Theorem}
\newtheorem{definition}[theorem]{Definition}
\newtheorem{example}[theorem]{Example}
\newtheorem{lemma}[theorem]{Lemma}
\newtheorem{proposition}[theorem]{Proposition}

\newcommand{\set}[1]{\{\,#1\,\}}

\newcommand{\cD}{\mathcal{D}}
\newcommand{\cE}{\mathcal{E}}
\newcommand{\cF}{\mathcal{F}}
\newcommand{\cG}{\mathcal{G}}
\newcommand{\cH}{\mathcal{H}}
\newcommand{\cI}{\mathcal{I}}
\newcommand{\cJ}{\mathcal{J}}
\newcommand{\cK}{\mathcal{K}}
\newcommand{\cM}{\mathcal{M}}
\newcommand{\cP}{\mathcal{P}}
\newcommand{\cR}{\mathcal{R}}
\newcommand{\cS}{\mathcal{S}}

\newcommand{\prednames}{\mathsf{Pred}}
\newcommand{\gprednames}{\mathsf{Gph}}
\newcommand{\sprednames}{\mathsf{Shp}}
\newcommand{\arity}{\mathsf{arity}}
\newcommand{\constnames}{\mathsf{Const}}
\newcommand{\shapenames}{\mathsf{Shp}}
\newcommand{\dshapenames}{\mathsf{DShp}}
\newcommand{\varnames}{\mathsf{Var}}
\newcommand{\ground}{\mathsf{ground}}
\newcommand{\dom}{\mathsf{dom}}
\newcommand{\tup}[1]{\bar{#1}}
\newcommand{\sem}[1]{\llbracket{#1}\rrbracket}

\newcommand{\OMIT}[1]{}

\newcommand{\geqn}[2]{\exists^{\geq #1}#2.}

\newcommand{\gDef}{{\color{orange} \ \coloneqq \ }}
\newcommand{\gMid}{{\color{orange} \, \big|\, }}
\newcommand{\gEnd}{{\color{orange} \ .\ }}

\newcommand{\mcomment}[2]{\ifmmode\margincomment{#1}{#2}\else\footcomment{#1}{#2}\fi}
\newcommand{\footcomment}[2]{{\color{blue}\textbf{(#1)}}\footnote{\textbf{#1:} #2}}
\newcommand{\margincomment}[2]{{\color{blue}\textbf{(#1)}}\footnotemark\marginnote{\tiny\textsuperscript{\thefootnote}\textbf{#1:} #2}}

\newcommand{\exrel}[1]{\textsl{#1}}
\newcommand{\exshape}[1]{\textsl{#1}}
\newcommand{\exnode}[1]{\textit{#1}}
\newcommand{\exvar}[1]{\MakeUppercase{#1}}

\newcommand{\exenrol}{\exrel{enrolsIn}}
\newcommand{\exprereq}{\exrel{prereq}}
\newcommand{\expass}{\exrel{passed}}
\newcommand{\excredit}{\exrel{credit}}
\newcommand{\exmajor}{\exrel{major}}

\newcommand{\exada}{\exnode{Ada}}
\newcommand{\exbo}{\exnode{Bo}}
\newcommand{\excal}{\exnode{Cal}}
\newcommand{\exCompliant}{\exshape{Compliant}}

\newcommand{\exs}{\exshape{s}}
\newcommand{\exa}{\exnode{a}}
\newcommand{\exb}{\exnode{b}}
\newcommand{\exrp}{\exrel{p}}
\newcommand{\exr}{\exrel{r}}
\newcommand{\exq}{\exrel{q}}

\newcommand{\shdef}[1]{\mathbf{def}(#1)}
\newcommand{\shtarget}[1]{\mathbf{tgt}(#1) }

\newcommand{\ruledefaultearned}{\text{$r_1$}}
\newcommand{\rulemathstatearnsocstat}{\text{$r_2$}}
\newcommand{\rulemathdepcompliant}{\text{$r_3$}}
\newcommand{\rulemathdepearn}{\text{$r_4$}}
\newcommand{\shapedef}{\text{$\textsl{C}_{\text{d}}$}}
\newcommand{\shapetgt}{\text{$\textsl{C}_{\text{t}}$}}

\tikzset{
	graphnode/.style={
		fill=black!15, rounded corners=3pt, inner sep=3pt
	},
	graphnodestudent/.style={
		fill=orange!40, rounded corners=3pt, inner sep=3pt
	},
	graphnodecourse/.style={
		fill=blue!20, rounded corners=3pt, inner sep=3pt
	},
	edgeprereq/.style={
		draw=black, text=black
	},
	edgeenrol/.style={
		draw=orange!80!black, text=orange!80!black
	},
	edgepass/.style={
		draw=blue!80!black, text=blue!60!black
	}
}

 \renewcommand{\mcomment}[2]{}            %

\newcommand{\filip}[1]{\mcomment{Filip}{#1}}
\newcommand{\mantas}[1]{\mcomment{Mantas}{#1}}

\newcommand{\iovka}[1]{\mcomment{Iovka}{#1}}

\newcommand{\shqiponja}[1]{\mcomment{Shqiponja}{#1}}

\newcommand{\np}{\textsc{NP}}
\newcommand{\nexptime}{\textsc{NExp\-Time}}
\newcommand{\exptime}{\textsc{ExpTime}}
\newcommand{\ptime}{\textsc{PTime}\xspace}

\makeatletter
\@ifclasswith{article}{final}{%
  \newcommand{\new}[1]{#1}%
  
}{%
  \newcommand{\new}[1]{\textcolor{blue}{#1}}
  
}
\makeatother

\newif\ifExtended

 \Extendedtrue

\ifExtended
\title{Combining Shapes and Rules (Extended Version)}
\else
\title{Combining Shapes and Rules}
\fi

\author {
    Shqiponja Ahmetaj \textsuperscript{\rm 1},
    Iovka Boneva \textsuperscript{\rm 2},
    Jan Hidders \textsuperscript{\rm 3},
    Maxime Jakubowski \textsuperscript{\rm 1},
    Jose-Emilio Labra-Gayo \textsuperscript{\rm 4},
    Wim Martens \textsuperscript{\rm 5},
    Filip Murlak \textsuperscript{\rm 6},
    Cem Okulmus \textsuperscript{\rm 7},
    Anouk Michelle Oudshoorn \textsuperscript{\rm 1},
    Ognjen Savkovi\'c \textsuperscript{\rm 8},
    Mantas \v{S}imkus \textsuperscript{\rm 1},
    Dominik Tomaszuk \textsuperscript{\rm 9}
}
\affiliations {
    \textsuperscript{\rm 1} TU Wien, Austria\\
    \textsuperscript{\rm 2} Univ. Lille, F-59000 Lille, France\\
    \textsuperscript{\rm 3} Birkbeck, University of London, UK\\
    \textsuperscript{\rm 4} University of Oviedo, Spain\\
    \textsuperscript{\rm 5} University of Bayreuth, Germany\\
    \textsuperscript{\rm 6} University of Warsaw, Poland\\
    \textsuperscript{\rm 7} Paderborn University, Germany\\
    \textsuperscript{\rm 8} Free University of Bolzano, Italy\\
    \textsuperscript{\rm 9} University of Bialystok, Poland\\
}

\begin{document}

\maketitle
%

\begin{abstract}
Shape languages such as SHACL allow verifying structural properties of graph-shaped data. The current standardization effort on SHACL 1.2 aims to 
enrich the language with a Datalog-like rule-based inference mechanism.
While the semantics of the two formalisms are currently defined independently, rules and shapes can naturally interact: rules could allow inferring facts that affect shape validation, and validation results could trigger new rules. In this paper, we explore a natural method of defining global semantics for interacting rules and shapes, based on a semantics of rules and a semantics of shapes. We apply it to the stable model semantics for rules and three different semantics for shapes 
--- supported models, least fixed point, and greatest fixed point ---
and show that in all three cases validation is \np-complete in data complexity and \nexptime-complete in combined complexity. We also propose a notion of layering for interacting rules and shapes that ensures \textsc{PTime} validation. 
\end{abstract}




\section{Introduction}
\label{sec:introduction}

SHACL has emerged as one of the most enthusiastically adopted tools from the Semantic Web community in recent years. This is evidenced
by the ongoing effort to extend the standard towards SHACL 1.2, which is currently under discussion in the W3C Data Shapes Working Group \cite{W3CDataShapes}.
Among the most anticipated additions are \emph{SHACL Rules}, a framework for inferring new triples~\cite{ShaclRules}.
While a tentative format for these rules has already begun to take shape and while rules can naturally be employed as a stand-alone formalism, a fundamental question is still open: \emph{How can SHACL shapes and rules be combined in a principled way?}

The forthcoming SHACL rules are expected to support both recursion and negation, and the standard is likely to provide a well-defined semantics only for suitably stratified cases. Combining SHACL with rules can easily break this assumption. In particular, rules that are non-recursive in isolation may become recursive once they consume the output of certain shapes and feed into others, thereby inducing cyclic dependencies across the two formalisms.


Semantics of recursion in the presence of negation has been studied extensively for both rules and shapes, leading to several proposals balancing expressive power, intuitiveness, and complexity \cite{GelfondL88, vanGelder1991wellFounded,corman2018semantics,andresel2020stable,BJ21,OS24,ahmetaj2026commonfoundationsrecursiveshape}. \emph{Stable model}, \emph{well-founded}, \emph{least fixed point}, and \emph{greatest fixed point} semantics 
can be applied to both formalisms. 

We believe it should be possible to use different semantics for 
shapes and rules, as they serve different purposes.
Rules are about \emph{inferring new information}, whereas SHACL constraints \emph{ensure the validity} of data 
under some criteria. Balancing these two modes of reasoning in a single unified setting is a challenge, which is where our work comes in: we propose semantics for arbitrarily interacting shapes and rules and analyze its complexity.


\ifExtended
To understand the demand better, we studied use cases presented as issues for the forthcoming SHACL rules specification (see the appendix).
\else
To understand the demand, we studied use cases~\cite{arxiv}, presented as issues for the forthcoming specification of SHACL rules. 
\fi
They provide 
compelling 
evidence that users need to layer rules on top of shape validation, and vice versa. 
We distill it into the following two postulates:

\begin{itemize}
\item provide support for \emph{deriving new graph edges}
based on all available information (input data, validation results, previously derived facts); 
\item provide support for \emph{validation of shape expressions} based on all available information (input data, validation results, previously derived facts).
\end{itemize}
To realize these postulates we propose a method to define semantics of arbitrary combinations of shapes and rules, with rules referencing shapes and shapes being fully aware of derived facts. Moreover, we identify two well-behaved fragments that are sufficient to cover the analyzed use cases. Crucially, the method is not tied to any specific semantics for shapes or rules and can thus
be applied to whichever base semantics for recursion the eventual SHACL standard adopts, as well as to other shape languages such as ShEx \cite{prudhommeaux2014shapeExpressions}. 


Our contributions can be summarized as follows.

\begin{itemize}
\item{We propose a general approach to defining semantics for arbitrary interactions between shapes and rules based on independently specified semantics for each formalism. This method is inspired by Rosati's approach to combining rules and ontologies~\cite{rosati2006dllog}.}
\item We apply the method to the stable model semantics for rules and the supported model, least fixed point, and greatest fixed point semantics for shapes.
\item We characterize the computational complexity of the resulting formalisms: we show that validation is $\np$-complete in data complexity
and $\nexptime$-complete in combined complexity (which matches the complexity of Datalog under the stable model semantics).
\item To recover tractability in data complexity, we identify a \emph{monotone} fragment via syntactic restrictions on rules and shapes, and show it is tight: relaxing any single restriction leads to $\np$-hardness.

\item We also introduce the \emph{layered} fragment, based on a semantic decomposition of the signature into layers,  which strictly generalizes the notion of stratification from logic programming. 
We further identify
$\ptime$-layerings, 
and show that every stratified combination of rules and shapes admits a $\ptime$-layering.

\item We provide a prototype implementation for the stratified fragment and demonstrate that for simple combinations of shapes and rules it scales linearly with data size on a generated dataset.
\end{itemize}
\ifExtended
All proofs are provided in the appendix.
\else
All proofs are provided in \cite{arxiv}.
\fi

\begin{figure}[t]
\small
\begin{center}
    \resizebox{!}{3cm}{
\begin{tikzpicture}[->, >=stealth, x=1cm, y=0.8cm, edge/.style={->}]
\begin{scope}[yshift=-0.35cm] 
	\node[graphnode] (soc) at (1,2) {\exnode{soc}};
	\node[graphnodestudent] (bo) at (3,2) {\exbo};
\end{scope}
\begin{scope}[] 
	\node[graphnode] (math) at (1,0) {\exnode{math}};
	\node[graphnodestudent] (ada) at (3,0) {\exada};
	\node[graphnodestudent] (cal) at (3,-1.5) {\excal};
\end{scope}
\begin{scope}[xshift=-0.7cm,yshift=-0.35cm] 
	\node[graphnodecourse] (sstat) at (8.8,2) {\exnode{soc.stat}};
	\node[graphnodecourse] (surban) at (6,2) {\exnode{soc.urb}};
\end{scope}
\begin{scope}[xshift=-0.7cm] 
	\node[graphnodecourse] (mstat1) at (8.8,0) {\exnode{math.stat1}};
	\node[graphnodecourse] (mstat2) at (6,0) {\exnode{math.stat2}};
	\node[graphnodecourse] (metastat) at (8.8,-1.5) {\exnode{meta.stat}};
\end{scope}
\path
(surban) edge node[below]                              {\exprereq} (sstat)
(mstat2) edge node[above]                              {\exprereq} (mstat1)
(bo) 	 edge[bend left=25,pos=0.7] node[sloped,below] {\expass} (sstat)
(ada) 	 edge[bend right=15,pos=0.8] node[sloped,below=-2pt] {\expass} (mstat1)
(bo)     edge node[above]                              {\exmajor} (soc)
(ada)    edge node[below]                              {\exmajor} (math)
(bo) 	 edge node[below]                              {\exenrol} (surban)
(ada)    edge node[sloped,below,pos=0.75]              {\exenrol} (surban)
(cal)    edge node[above]     {\excredit} (metastat)
(cal)    edge node[sloped,above,pos=0.3]    {\exenrol} (mstat2)
;
\end{tikzpicture}
}

\end{center}
\caption{The data graph $\cG_1$.}
\label{fig:running-example-graph}
\end{figure}
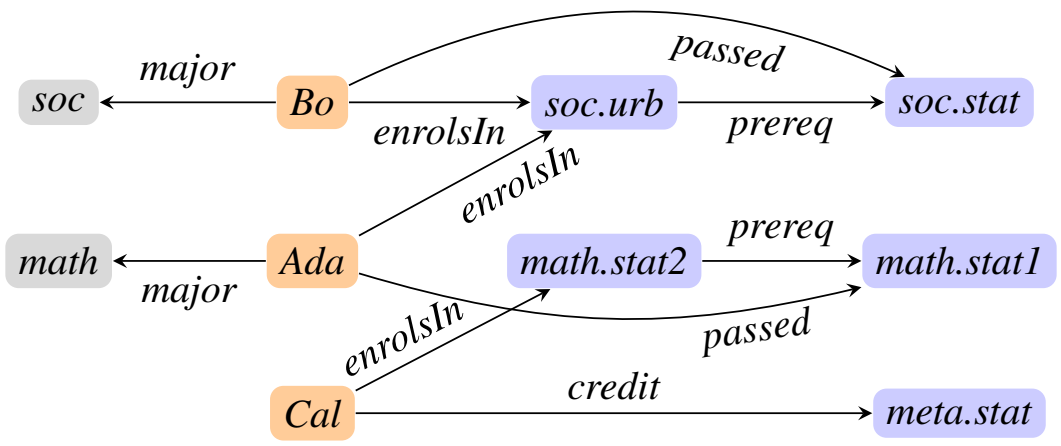

\paragraph{Motivating Example.}
\label{sec:example}
Consider a university graph data\-base with information about courses and their prerequisites, students' major curricula, the courses students enroll in, whether they passed a course, and the credits they have earned.
An example graph $\cG_1$ is in Figure~\ref{fig:running-example-graph}, with four courses from the sociology and mathematics curricula, and a meta course that represents a credit in basic statistics.
There are two regular students \exada{} and \exbo{} who major in mathematics and sociology, respectively, and have each passed one course, and an occasional student \excal{} who has obtained a credit for $\exnode{meta.stat}$ from another university.

We impose that regular students must have earned a credit for all the prerequisites of the courses they enroll in.
This is captured by the shape \exCompliant{} and its associated target:
\begin{align*}
	\tag{\shapetgt} 
	\shtarget{\exCompliant} &\!=\! \exists\exmajor.\top\\
	\tag{\shapedef}
	\shdef{\exCompliant} &\!=\! \exenrol \!\circ\! \exprereq \cup \excredit\equiv \excredit
\end{align*}
The shape must be verified in all nodes that have an outgoing \exmajor{} edge (\shapetgt).
It holds at a node $v$ if both paths in (\shapedef) reach the same nodes from $v$. As the left path includes all \excredit{} edges, this means that $v$ has credits for all prerequisites of its enrolled courses.
For example, from \exada{} the left path reaches \exnode{soc.stat}, but the right path reaches no node, and similarly for \exbo{}.
Hence, $\cG_1$ is not valid w.r.t.\ \exCompliant{}, as \exada{} and \exbo{} are targets but do not satisfy the shape.

By default, a credit is obtained when a course has been passed, as captured by \emph{rule} (\ruledefaultearned) below. It is also possible to earn a credit for a course by earning a credit for a similar course from another curriculum, as in rule (\rulemathstatearnsocstat).
{
 \setlength{\abovedisplayskip}{2pt}
 \setlength{\belowdisplayskip}{2pt}
\begin{align}
	\tag{\ruledefaultearned} \excredit(\exvar{S},\exvar{C}) &\leftarrow \expass(\exvar{S},\exvar{C})\\
	\tag{\rulemathstatearnsocstat} \excredit(\exvar{S},\exnode{soc.stat}) &\leftarrow \excredit(\exvar{S},\exnode{math.stat1})
\end{align}
}
Applying rules~(\ruledefaultearned) and~(\rulemathstatearnsocstat) to $\cG_1$ would add the implicit edges $\excredit(\exbo, \exnode{soc.stat})$, $\excredit(\exada, \exnode{math.stat1})$ and $\excredit(\exada, \exnode{soc.stat})$.
Then \exada{} and \exbo{} would both satisfy the shape \exCompliant{}; e.g., from \exada{} both paths in (\shapedef) now reach \exnode{math.stat1} and \exnode{soc.stat}. Layering shapes on top of rules, or vice versa, occurs naturally in many applications. However, an even tighter interaction is possible.

Under (\shapetgt), the compliance constraint does not apply to the student \excal{}. But the math department requires sufficient credits for those who enrol in advanced courses such as \exnode{math.stat2}.
This is expressed by placing a shape atom in the head of a rule, which imposes a constraint rather than allowing derivation of new facts:
{
 \setlength{\abovedisplayskip}{3pt}
 \setlength{\belowdisplayskip}{3pt}
\begin{align*}
	\tag{\rulemathdepcompliant} \exCompliant(\exvar{S}) \leftarrow\; & \exenrol(\exvar{S}, \exnode{math.stat2}) \\
	\tag{\rulemathdepearn} \excredit(\exvar{S}, \exnode{math.stat1})\leftarrow\; & \excredit(\exvar{S}, \exnode{meta.stat}), \\[-.2em]
	&\neg \exmajor(\exvar{S}, \exnode{math})
\end{align*}
}%
Rule (\rulemathdepcompliant) requires that students who enroll in \exnode{math.stat2} satisfy the shape \exCompliant{}, and rule (\rulemathdepearn) ensures that for students who do not major in mathematics, a credit for \exnode{meta.stat} counts as a credit for \exnode{math.stat1}.
Then \excal{} becomes a target for shape \exCompliant{} and satisfies the constraint.

The most complex scenario appears when shapes and rules can circularly depend on each other. Suppose 
that credit via a similar-course transfer is granted only to students who are not already \exCompliant{}, replacing (\rulemathdepearn) with rule~($r_5$) below. Our semantics (Definition~\ref{def:semantics-reduct}) addresses those cases:
{
 \setlength{\abovedisplayskip}{2pt}
 \setlength{\belowdisplayskip}{0pt}
\begin{align*}
\tag{\text{$r_5$}} \excredit(\exvar{S}, \exnode{math.stat1}) \leftarrow\; & \excredit(\exvar{S}, \exnode{meta.stat}), \\[-.2em]
& \neg \exCompliant (\exvar{S})
\end{align*}
}

\section{Data, Shapes, and Rules}
\label{sec:skb}

We assume countably infinite, pairwise disjoint sets $\prednames,$ $\varnames, \constnames$  of \emph{predicates}, \emph{variables}, and \emph{constants}, respectively.
Each predicate $p\in \prednames $ has an associated non-negative integer
\emph{arity}, written as  $\arity(p)$.
Elements of $\varnames\cup\constnames$ are called \emph{terms}.
An \emph{atom} is an expression of the form $p(\tup{t})$, where $p \in \prednames$ and $\tup{t}$ is tuple of terms with $|\tup{t}|=\arity(p)$.
An atom is \emph{ground} if it contains no variables.
An \emph{interpretation} $\cI$ is a \emph{finite} set of ground atoms.
For an interpretation $\cI$ and a set $\Sigma \subseteq \prednames $, we write $\cI|_{\Sigma}$ for the restriction of $\cI$ to the atoms $p(\tup{t})$ with $p \in \Sigma$.
We say that $\cI$ is an interpretation \emph{over} $\Sigma$ if $\cI|_{\Sigma} = \cI$. We write $\dom(\cI)$ for the set of all constants occurring in atoms in $\cI$.
{
We distinguish two disjoint countable sets $\gprednames\subseteq \prednames$ of binary \emph{graph} predicates (or \emph{role names}), and $\sprednames \subseteq \prednames$ of unary \emph{shape} predicates called \emph{shape names}.}
%
A \emph{data graph} $\cG$ is an interpretation over $\gprednames$.
A \emph{decorated data graph} $\cD$ is an interpretation over
$\gprednames\cup\sprednames$.
For every interpretation $\cI$, the restriction $\cI|_{ \gprednames}$ is a data graph, whereas $\cI|_{ \gprednames \cup \sprednames}$ is a decorated data graph. A \emph{decoration} of a data graph $\cG$ is a decorated data graph $\cD$ such that $\cD|_{ \gprednames} = \cG$. 

\begin{example}
\label{ex:graph-interpretation}
In 
our example, $\exCompliant \in \sprednames$ and $\{\exmajor,\allowbreak \exenrol, \expass, \exprereq, \excredit\} \subseteq \gprednames$.
The graph $\cG_1$ corresponds to the data graph $\cI_1$ with ground atoms $p(v_1, v_2)$ for all edges from $v_1$ to $v_2$ labeled by $p$ in $\cG_1$.
The interpretation $\cD_1 = \cI_1\! \cup\! \{\exCompliant(\exada), \exCompliant(\exbo)\}$ is a decorated data graph.
\end{example}

\paragraph{\mbox{Shape-based~schemas}.}
Conceptually, a shape-based sche\-ma $\cS$ is a syntactic description of a set $\sem{\cS}$ of correctly decorated data graphs.
This means that schemas have no access to predicates from $\prednames \setminus (\sprednames \cup \gprednames)$. 

For concreteness, we work with a specific shape-based schema language, modeled after the abstraction of SHACL given by \citet{ahmetaj2026commonfoundationsrecursiveshape}. Its \emph{shape expressions} $\varphi$ and \emph{path expressions} $\pi$ are given by the grammar: 
{\small 
\begin{align*}
\varphi \gDef \
  & \bot
  \gMid \top
  \gMid \mathsf{test}[\alpha]
  \gMid s
  \gMid \neg \varphi
  \gMid \varphi \lor \varphi
  \gMid \varphi \land \varphi 
  \gMid \geqn{k}{\pi}{\varphi}
  \gMid \pi \equiv p
  \gEnd\\
  \pi \gDef \
  & p \gMid p^{-} \gMid \pi \cup \pi \gMid \pi \circ \pi \gMid \pi^* \gEnd%
\end{align*}}%
where 
$s$, $p$, and $k$ range over shape names, role names, and natural numbers, respectively, and $\alpha$ in $\mathsf{test}[\alpha]$ represents any of a fixed collection of concrete conditions, such as comparisons with constants, e.g., $\mathsf{test}[>\!5]$.
We write $\exists \pi.\varphi$ for $\exists^{\geq 1} \pi.\varphi$, and  $\forall \pi.\varphi$ for $\neg(\exists \pi.\neg\varphi)$. 

The semantics of shape expressions in a decorated data graph $\cD$ is given in Table~\ref{tab:shapes-semantics}. In the table, $\sem{\pi}_{\cD}^v$ denotes the set of nodes accessible in $\cD$ from $v$ by a sequence of edges whose labels match the path expression $\pi$; the minus in $p^-$ indicates that the edge is traversed backwards.

A \emph{target expression} $\tau$ is a restricted shape expression given by the grammar, where $p$ is a role name: 
\[
\tau \gDef  \exists p.\top \gMid \exists p^-.\top
\gEnd
\]

\begin{table}[tb]
    \centering
    \begin{tabular}{p{1.5cm}p{6cm}}
    \toprule
    $\varphi$ & $\sem{\varphi}_{\cD} \subseteq \dom(\cD)$ \\
    \midrule
    $\bot$, $\top$  & $\emptyset$, $\dom(\cD)$, respectively\\
    $\mathsf{test}[\alpha]$ & $\big\{a\in \dom(\cD) \mid a \text{ satisfies } \alpha \big\}$\\
    $s$ & $\big\{a\in \dom(\cD) \mid s(a) \in \cD\big\}$\\
    $\neg \varphi_1$ & $\dom(\cD)  \setminus \sem{\varphi_1}_\cD$\\
    $\varphi_1 \lor \varphi_2$ & $\sem{\varphi_1}_\cD \cup \sem{\varphi_2}_\cD$\\
    $\varphi_1 \land \varphi_2$ & $\sem{\varphi_1}_\cD \cap \sem{\varphi_2}_\cD$\\
    $\geqn{k}{\pi}{\varphi_1}$ & $\big\{v \in \dom(\cD)\mid \#\big(\sem{\pi}_{\cD}^v \cap \sem{\varphi_1}_\cD\big) \geq k \big\}$\\
    $\pi \equiv p$ & $\big\{v\in\dom(\cD) \mid \sem{\pi}_\cD^v = \sem{p}_\cD^v \big\}$\\
    \bottomrule
    \end{tabular}
        \caption{Semantics of shape expressions.
    }
    \label{tab:shapes-semantics}
    \vspace*{-1.5em}
\end{table}

A \emph{schema} $\cS$ is a
finite set of \emph{shape declarations} of the form $\shdef{s}=\varphi$ and \emph{target declarations} of the form $\shtarget{s}=\tau$ where $s$ is a shape name, $\varphi$ is a shape expression, and $\tau$ is a target expression.
We assume that each shape declaration has  a different shape name $s$.
If $\cS$ contains a declaration $\shdef{s}=\varphi$, we say $s$ is \emph{declared in} $\cS$. \new{Target declarations may use declared shape names only.}
We write $\dshapenames_\cS$, $\shapenames_\cS$, and $\prednames_\cS$  for the sets of shape names declared in $\cS$, shape names used in $\cS$, and predicates used in $\cS$, respectively.

A decorated data graph $\cD$ over $\gprednames \cup \shapenames_{\cS}$ \emph{conforms to $\cS$ under the supported models semantics (SuMS)} if
\begin{itemize}
\item $\sem{s}_\cD\! =\! \sem{\varphi}_\cD$ for each shape declaration $\shdef{s}\!=\!\varphi$; and
\item $\sem{s}_\cD\!\supseteq\! \sem{\tau}_\cD$ for each target declaration $\shtarget{s}\!=\!\tau$ in $\cS$.
\end{itemize}

\begin{example}
\label{ex:decorated-graph-conforms-schema}
Let $\cS_1$ be the schema with a single shape $\exCompliant$ defined as in the running example. 
Continuing on from Example~\ref{ex:graph-interpretation}, we extend the previous interpretation $\cI_1$ to get $\cI'_1 = \cI_1 \cup \{\excredit(\exbo, \exnode{soc.stat}), \allowbreak \excredit(\exada, \exnode{math.stat1}), \allowbreak \excredit(\exada, \exnode{soc.stat})\}$
and the data graph 
$\cD'_1 = \allowbreak \cI'_1 \cup \{\exCompliant(x) \mid x \in \dom(\cG_1) \setminus \{\excal\}\}$. Then $\sem{\exists \exmajor.\top}_{\cD'_1} = \{\exada, \exbo\}$, and $\sem{\exCompliant}_{\cD'_1}$ and $\sem{\exenrol \circ \exprereq \cup \excredit \equiv \excredit}_{\cD'_1}$  are both equal to $\dom(\cG_1)\setminus\{\excal\}$, 
thus $\cD'_1$ conforms to $\cS_1$ under SuMS.
\end{example}

Following \citet{andresel2020stable}, one can also define the \emph{stable models semantics (SMS)} for schemas. As long as negation is used in a stratified  way, SMS coincides with the familiar least fixed point semantics (LFP), defined below.

The LFP semantics is defined only for \emph{stratified} schemas, which admit a partitioning of $\shapenames_\cS$ into \emph{strata} $\Sigma_0, \dots, \Sigma_n$, such that declarations of shape names from $\Sigma_i$ use shape names only from $\Sigma_0 \cup \dots \cup \Sigma_i$ and may contain subexpressions of the form $\lnot \psi$ only if either $\psi$ uses no shape names or $\psi=s$ for some  $s \in \Sigma_0 \cup \dots \cup \Sigma_{i-1}$.\mantas{Note that the usage of $\forall \pi.\varphi$ as a shorthand for $\neg(\exists \pi.\neg\varphi)$ instead of a primitive causes  a small issue: any shape name occurring in $\forall \pi.\varphi$ always breaks stratification according to this definition. More broadly, I think the schema $\{def(s)=\forall \pi.s\}$ should be considered stratified.} \filip{During the discussion we realised that the universal quantifier breaks stratification: it is not monotone when new edges can be added to the graph. In the previous paper it was ok, because we only modified shape assignments. Actually, $\pi \equiv p$ is not monotone either, but it is fine because it does not involve shapes at all, and non-shape predicate names will be from strictly  lower strata anyway. Now, we could have a different definition of stratification here and different for the whole KBs, but this would require explanations. For now, it will be best to leave it all as is. We can always revisit it later.}
A decorated data graph $\cD$  over $\gprednames \cup \shapenames_{\cS}$  \emph{conforms to $\cS$ under LFP}  if
\begin{itemize}
\item for each $i$, $\cD|_{\gprednames\cup \Sigma_0 \cup \dots \cup \Sigma_i}$ is the \emph{least} (w.r.t.\ inclusion of sets of ground
 atoms) decorated data graph $\cD'$ over $\gprednames \cup \Sigma_0 \cup \dots \cup \Sigma_i$ with $\dom(\cD')\subseteq\dom(\cD)$
such that 
\smallskip
\centerline{$\cD'|_{\Gamma \cup \Sigma_0 \cup \dots \cup \Sigma_{i-1}} = \cD|_{\Gamma \cup \Sigma_0 \cup \dots \cup \Sigma_{i-1}}$}
\smallskip
\noindent for $\Gamma = (\shapenames_\cS \setminus \dshapenames_\cS) \cup \gprednames$  and $\sem{s}_{\cD'} = \sem{\varphi}_{\cD'}$ for each shape declaration $\shdef{s}\!=\!\varphi$
in $\cS$ with $s\in \Sigma_i$; and
\item $\sem{s}_\cD \supseteq \sem{\tau}_\cD$ for each target declaration 
$\shtarget{s}\!=\!\tau$ in $\cS$.
\end{itemize}
The \emph{greatest fixed point semantics (GFP)} is defined analogously, with \emph{least} replaced by \emph{greatest} in the first bullet.
For $\mathsf{X} \in \{\mathsf{SuMS},\mathsf{LFP}, \mathsf{GFP}\}$, we 
write $\sem{\cS}_{\mathsf{X}}$ for the set of decorated data graphs that conform to $\cS$ under $\mathsf{X}$, and
say a data graph $\cG$ is \emph{$\mathsf{X}$-valid \mbox{w.r.t.}~$\cS$} iff $\sem{\cS}_{\mathsf{X}}$ contains a decoration of $\cG$. For schemas without recursion, these semantics coincide.



\paragraph{Rules.}
Unlike schemas, rules have access to all predicates, including shape names. A \emph{rule} $r$ is an expression of the form

\centerline{$H \leftarrow B_1, \dots , B_n, \lnot B_{n+1}, \dots , \lnot B_m,$}

\noindent
where $H, B_1, \ldots, B_m$ are atoms over $\prednames$. We refer to expressions of the form $\lnot B$ as \emph{negated atoms}.
We only consider \emph{safe} rules, in which all variables appearing in the rule must also occur in $B_1,\dots,B_n$.
We call $head(r) = H$ the \emph{head} of $r$ and $body(r) = \{B_1, \dots, B_n, \lnot B_{n+1}, \dots \lnot B_m\}$ the \emph{body} of $r$. We also let $body^+(r)=\{B_1, \ldots, {B_n}\}$ and $body^-(r)=\{{B_{n+1}}, \ldots, {B_m}\}$. We also allow rules 
with an empty head of the form ${\leftarrow B_1, \dots, B_n, \lnot B_{n+1}, \dots, \lnot B_m}$, and call them \emph{denial constraints}.
Note that rules may use all predicates---including role and shape names---in both the head and the body. As we will see soon, shape and non-shape predicates in the head will be interpreted differently. Intuitively, non-shape predicates in the head generate facts, whereas shape names in the head generate constraints, in the spirit of target declarations.

A \emph{rule-set} $\cR$ is a finite set of rules. A rule or rule-set containing no variables is \emph{ground}. 
A \emph{fact} is a ground rule of the form $H\!\gets$, often simply written as an atom $H$, omitting the arrow. For a rule-set $\cR$ and an interpretation $\cI$, we write $\cR \cup \cI$ for the rule-set obtained from $\cR$ by adding each atom from $\cI$ as a fact.
A rule is \emph{positive} if 
it contains no negated atoms in the body; a rule-set is \emph{positive} if it contains only positive rules. A \emph{ground instance} of a rule $r$ \mbox{w.r.t.} a finite set $D$ of constants is a ground rule $r'$ that can be obtained by substituting each variable in $r$ with some constant from $D$. We write $\ground(r, D)$ for the set of all ground instances of $r$ \mbox{w.r.t.} $D$. For a rule-set $\cR$, the \emph{grounding}  of $\cR$ \mbox{w.r.t.} $D$, written as  $\ground(\cR, D)$, is the set $\bigcup_{r \in \cR}\ground(r, D)$ of all ground instances of rules from $\cR$ \mbox{w.r.t.} $D$. We write $\dom(\cR)$ the set of constants appearing in $\cR$ and $\prednames_\cR$ for the set of predicates appearing in $\cR$.

An interpretation $\cI$ \emph{satisfies} a ground
rule $r$, if whenever
$body^+(r)\subseteq \cI$ and $body^-(r) \cap \cI = \emptyset$, then $head(r)\in \cI$. If $r$ is a ground denial constraint, $\cI$ \emph{satisfies} $r$ if $body^+(r) \not\subseteq \cI$ or $body^-(r) \cap \cI \neq \emptyset$. An interpretation $\cI$ is a \emph{model} of a ground rule-set $\cR$ if $\cI$ satisfies every rule in $\cR$.
We say $\cI$ is a \emph{minimal model} of a ground rule-set $\cR$, if $\cI$ is  a model of $\cR$ and no strict subset of $\cI$ is a model of $\cR$.
The stable model semantics of rule-sets is defined using the well-known \textit{Gelfond-Lifschitz reduct} \cite{GelfondL88} and is incorporated in Definition~\ref{def:semantics-reduct}. 

\section{Shaped Knowledge Bases}
 {A \emph{shaped knowledge base (SKB)} is a triple $\cK=(\cG,\cR,\cS)$,
consisting of a data graph $\cG$, a rule-set $\cR$, and a schema $\cS$ \new{with $\sprednames_\cS \subseteq\dshapenames_\cS$}.
As shown in the motivating example, rules and schemas may depend on each other.
In the presence of cyclic dependencies, neither component can  be evaluated before the other. We therefore consider a common candidate interpretation, whose shape atoms are used when evaluating the rules, while its restriction to graph and shape predicates is checked independently against the chosen schema semantics. 

To accommodate shapes in rules, 
shape names are thus treated as extensional predicates whose extensions can only be looked up in the provided interpretation, but are not affected by rule derivations. Conceptually, their treatment can be separated into two stages. Intuitively, first a {shape reduction} evaluates and removes all possibly negated shape atoms and produces an ordinary ground rule-set that may contain default negation over non-shape predicates and denial constraints. Any semantics for such rule-sets can then be applied. Since in this paper we focus on the standard stable-model semantics for rule-sets, we combine the shape reduction with the usual Gelfond-Lifschitz reduct in the following definition.}

\begin{definition}[Shape-Aware Reduct]
\label{def:semantics-reduct}
Assume a rule-set $\cR$ and an interpretation $\cI$. The \emph{reduct $\cR^{\cI}$ of $\cR$ \mbox{w.r.t.} $\cI$} is the ground positive program without shape atoms, obtained from $\ground(\cR, \dom(\cR))$ by the following steps: \begin{enumerate}
\item delete every rule whose body contains a shape atom $s(t)$ with $s(t)\not\in \cI$;
\item delete every rule whose body contains a negated atom $\lnot p(\tup{t})$ with $p(\tup{t})\in \cI$; 
\item delete every rule whose head is a shape atom $s(t)$ with $s(t)\in \cI$;
\item \label{item:step4} in the remaining rules, delete all shape atoms and all negated atoms (rules with shape atoms in the head turn into denial constraints).
\end{enumerate}
\end{definition}

\begin{definition}[Shape-Aware Stable Model]
  An interpretation $\cI$ is called a \emph{shape-aware stable model} of a rule-set $\cR$ if $\cI|_{\prednames \setminus \sprednames}$ is a minimal model of $\cR^{\cI}$. We write $\sem{\cR}$ for the set of all shape-aware stable models of $\cR$.
\end{definition}

In a similar way we can lift any semantics for rule-sets to the shape-aware setting. {A formalization of this
lifting 
based on the
notion of {shape reduction} is provided
\ifExtended
in the appendix.
\else
in the extended version~\cite{arxiv}.
\fi
} 
\filip{@Filip Add a short appendix, use the definition of shape reduction already provided.} \filip{I am running out of time... But we did discuss in detail how to do this, so in the worst case maybe Shqiponja could deal with it?}\shqiponja{the alternative definitions which separate the shape reduction from the chosen semantics for rules is now in the appendix. I also show that for the stable model semantics the two coincide. The question remains whether we want to put the other definitions in the body of the paper instead of these definitions, but we need to make sure we use consistenly the notions in the rest of the paper}

With the shape-aware stable model semantics in place, we can now define models of SKBs.
\begin{definition}
\label{def:skb}
Consider an SKB $\cK=(\cG,\cR,\cS)$ and
$\mathsf{X} \in \{\mathsf{SuMS},\mathsf{LFP}, \mathsf{GFP}\}$. An interpretation $\cI$ over $(\prednames \setminus \shapenames) \cup \shapenames_{\cS}$
with $\dom(\cI) \subseteq \dom(\cG)\cup\dom(\cR)$
is an $\mathsf{X}$-\emph{model} of $\cK$, if $\cI \in \sem{\cR \cup \cG}$ and
$\cI|_{ \gprednames \cup \sprednames}\in \sem{\cS}_{\mathsf{X}}$.
    We say that $\cK$ is $\mathsf{X}$-\emph{valid} if it has an $\mathsf{X}$-model. \filip{We postpone the discussion of cautious semantics. If Ognjen gets the complexity, we can bring it back.}
\end{definition}


Definition~\ref{def:skb} is compatible with the semantics of schemas and rule-sets: $\mathsf{X}$-models of $(\cG,\cR,\emptyset)$ coincide with stable models of $\cG \cup \cR$, provided that $\cR$ does not use shape names, and 
$\mathsf{X}$-models of $(\cG,\emptyset,\cS)$ coincide with decorations of $\cG$ that conform to $\cS$ under  $\mathsf{X}$ (because the stable model semantics of the empty rule-set ensures they agree with $\cG$ over $\prednames\setminus\shapenames$). In particular, $(\cG,\emptyset,\cS)$ is $\mathsf{X}$-valid iff $\cG$ is $\mathsf{X}$-valid \mbox{w.r.t.}~$\cS$.


\newcommand{\removesymbol}{{\color{red}\bm{\bm{\times}}}}
\newcommand{\remove}[1]{\removesymbol\, #1}
\newcommand{\removeother}[1]{#1}
    
\begin{example}
\label{ex:model}
To illustrate the definitions, consider the schema $\cS_2$ requiring an outgoing  $\exrp$-edge whenever there is an outgoing $\exq$-edge, and the rule-set $\cR_2$:
{
 \setlength{\abovedisplayskip}{2pt}
 \setlength{\belowdisplayskip}{2pt}
\begin{align*}
\cS_2 =&\; \{ \shdef{s} = \exists \exrp.\top,\ \shtarget{s} = \exists \exq.\top\} \\
\cR_2 =&\; \{\exs(\exvar{Y}) \leftarrow \exrp(\exvar{X}, \exvar{Y}),\;\;\exrp(\exvar{X},\exvar{Y}) \leftarrow \exq(\exvar{X}, \exvar{Y})\}
\end{align*}}
The SKBs below use $\cS_2$ and $\cR_2$ with two different graphs:
{
 \setlength{\abovedisplayskip}{2pt}
 \setlength{\belowdisplayskip}{2pt}
\begin{align*}
\cK_2 =&\; (\,\cG_2 = \{\exq(\exa, \exb), \exrp(\exb, \exb)\}, &&\cR_2, \cS_2\,) \\
\cK'_2 =&\; (\,\cG'_2 = \{\exq(\exa, \exb)\}, &&\cR_2, \cS_2\,) 
\end{align*}
}
Then the interpretation $\cI_2 = \cG_2 \cup \{\exrp(\exa, \exb), \exs(\exa), \exs(\exb)\}$ is a model of $\cK_2$, while $\cK'_2$ does not have a model.
%

The grounding of $\cR_2 \cup \cG_2$ is the set of rules below; those marked with $\removesymbol$ are removed in the reduct: $(\cR_2\cup\cG_2)^{\cI_2}$:
{
 \setlength{\abovedisplayskip}{2pt}
 \setlength{\belowdisplayskip}{2pt}
\begin{align*}
\remove{\exs(\exa)} & \removeother{\leftarrow \exrp(\exa, \exa)} & \exrp(\exa,\exa) & \leftarrow \exq(\exa,\exa)\\
\remove{\exs(\exb)} & \removeother{\leftarrow \exrp(\exa, \exb)} & \exrp(\exa,\exb) & \leftarrow \exq(\exa,\exb) & \exq(\exa,\exb) & \leftarrow\\
\remove{\exs(\exa)} & \removeother{\leftarrow \exrp(\exb, \exa)} & \exrp(\exb,\exa) & \leftarrow \exq(\exb,\exa)\\
\remove{\exs(\exb)} & \removeother{\leftarrow \exrp(\exb, \exb)} & \exrp(\exb,\exb) & \leftarrow \exq(\exb,\exb) & \exrp(\exb,\exb) & \leftarrow
\end{align*}
}
It is easy to check that $\cI_2|_{\prednames\setminus\sprednames} = \cG_2 \cup \{\exrp(\exa,\exb)\}$ is a minimal model of the above set of ground rules.

As for $\cK'_2$, the grounding of $\cR_2 \cup \cG'_2$ is as above excluding the `$\exrp(\exb,\exb)\!\!\leftarrow$' rule.
A shape-aware stable model $\cI$ of $(\cR_2\! \cup\! \cG'_2)$ is minimal, thus $\cI|_{\prednames\setminus\sprednames}\! =\! \{\exq(\exa,\exb), \exrp(\exa,\exb)\}$ ($\star$).
Now, if $\exs(\exb) \not\in \cI$, then in the reduct, the rule $\exs(\exb) \leftarrow \exrp(\exa,\exb)$ is not removed and yields an unsatisfied denial constraint.
Conversely, if $\exs(\exb) \in \cI$, then $\exb$ should have a $\exrp$-successor in order to satisfy $\cS_2$, which contradicts~($\star$).
\end{example}

Circular dependencies between shapes and rules may lead to surprising consequences.

\begin{example} 
\label{ex:shape-rule-circular-dependency}
Consider the SKB $\cK = (\cG, \cR, \cS)$ with
{
 \setlength{\abovedisplayskip}{2pt}
 \setlength{\belowdisplayskip}{2pt}
\begin{align*}
    \cG &= \{p(c,c)\} \quad\quad\quad\; \cS = \{\shdef{s} = \exists\, q.\top\}\\
    \cR &= \{s(X) \gets p(X,X),\;\; q(X,X) \gets s(X) \}.
\end{align*}
}
The decorated data graph $\cD = \{p(c,c),q(c,c),s(c)\}$ is a model of $\cK$ under all semantics ($\cS$ is non-recursive).
By the first rule, $s(c)$ holds in each model. By the second rule, so does $q(c,c)$. Using the minimality assumed in the definition of shape-aware stable models, we can conclude that $\cD$ is the unique model of $\cK$. 

This example illustrates circular dependency between the two components: the first rule requires $s(c)$, the schema validates $s(c)$ in the presence of $q(c,c)$, and the second rule derives $q(c,c)$ from $s(c)$. This behaviour is a consequence of allowing unrestricted cyclic interaction between rules and shapes. Layered SKBs will not display this kind of behaviour. 
\end{example}


\section{Computability and Complexity}
\label{sec:complexity}

The most basic computational problem related to SKBs is validity, which tests the existence of a model. 
Here and throughout the paper, combined complexity is measured with respect to the total size of all input components and data complexity is measured only with respect to the size of the input graph, while the schema and the rule set are assumed to be fixed. We assume that numerical constants in shapes are represented in binary and $\mathsf{test}[\alpha]$ can be evaluated in constant time.

\begin{theorem}\label{thm:model-existence}
For every $\mathsf{X} \in \{\mathsf{SuMS},\mathsf{LFP},\mathsf{GFP}\}$,  $\mathsf{X}$-validity of SKBs is $\np$-complete in data complexity and
$\nexptime$-complete in combined complexity. 
Further,
if predicate arities are bounded, 
data complexity remains
the same,
but
combined complexity drops to $\np^\np\!$-complete.
\end{theorem}

The intractability of the general setting is not surprising, as it is inherited from rule-sets with stable-model semantics. It is more intriguing that even SKBs with positive rule-sets are intractable, as long as circular references between shapes and rules are allowed. Let us illustrate the key phenomenon behind it.

\begin{example}
\label{ex:circular}
\renewcommand{\exa}{c}
Consider the SKB $(\cG,\cR,\cS) $ with $\cG=\{\exrp(\exa,\exa)\}$, 
\begin{align*}
\cR=\{ & \exs_\exists(\exvar{X})\ \gets \exrp(\exvar{X},\exvar{X}), \;\;  \exq(\exvar{X},\exa) \gets \exrp(\exvar{X},\exa) \land \exs_q(\exvar{X}),
\\ & \exr(\exvar{X},\exa) \gets \exrp(\exvar{X},\exa) \land \exs_r(\exvar{X})\}, \text{ and}\\
\cS=\{& \shdef{\exs_\exists}   = \exists\, (\exq \cup \exr).\top, \;\;
 \shdef{\exs_q}    = \exists\, \exq.\top,\\ & \shdef{\exs_r}    = \exists\, \exr.\top\}.
\end{align*}
The rule $\exs_\exists(\exvar{X})\gets \exrp(\exvar{X},\exvar{X})$ forces $\exs_\exists(\exa)$ to hold in every model. Consequently, $\exa$ must have a $\exq$-successor or an $\exr$-successor.
This leads to two incomparable interpretations
\begin{align*}
\cI_1 &= \cG \cup \set{\exs_\exists(\exa),\exs_q(\exa),\,\exq(\exa,\exa)},\\
\cI_2 &= \cG \cup \set{\exs_\exists(\exa),\exs_r(\exa),\,\exr(\exa,\exa)}.
\end{align*}
Because $\cS$ is not recursive, its SuMS, SMS, LFP, and GFP semantics coincide.
It follows that $\cI_1$ and $\cI_2$ are  incomparable models of $(\cG,\cR,\cS)$ under all these semantics.
\end{example}

The ambiguity illustrated in the example can be used to show intractability in data complexity as long as the setting is able to express any form of negative information. The following combination of conditions eliminates all sources of negative information.

\begin{definition}
\label{def:definite-fragment}
An SKB $(\cG,\cR,\cS)$ is \emph{monotone} if 
\begin{enumerate}[(a)]
\item $\cR$ is positive, 
\item $\cR$ contains no denial constraints, 
\item $\cR$ uses no shape names in rule heads,
\item $\cS$ does not use $\lnot$, 
\item $\cS$ does not contain expressions of the form $\pi\equiv p$, and
\item targets declared in $\cS$ do not mention predicates occurring in rule heads in $\cR$.
\end{enumerate}
\end{definition}

\begin{theorem}
\label{th:ptime-fragment}
For monotone SKBs, $\mathsf{X}$-validity is $\ptime$-complete in data complexity and $\exptime$-complete in combined complexity for all $\mathsf{X} \in \{\mathsf{LFP},\mathsf{GFP},\mathsf{SuMS}\}$. Moreover, $\mathsf{GFP}$-validity and $\mathsf{SuMS}$-validity coincide.
\end{theorem}

Dropping any condition in Definition~\ref{def:definite-fragment} leads to intractability in data complexity.

\begin{proposition}
\label{prop:np-encodings}
Let $\mathsf X\in\{\mathsf{LFP},\mathsf{GFP}\}$. For each of the conditions (a)--(f) in Definition~\ref{def:definite-fragment}, there is a rule-set $\cR$ and a schema $\cS$ (using only shape expressions of the form $\exists r.\top$, $\lnot \exists r.\top$, and $r\equiv s$) such that 
$\cR$ and $\cS$
satisfy the remaining five conditions in Definition~\ref{def:definite-fragment} and the problem of deciding $\mathsf X$-validity of $(\cG,\cR,\cS)$ for a given data graph $\cG$ is $\np$-hard.
\end{proposition}


\section{Layered SKBs}
\label{sec:layered}
In this section, we explore \emph{stratification} for SKBs. A rule-set $\cR$ is \emph{stratified} if $\prednames_\cR$ can be partitioned into $\Sigma_0, \Sigma_1, \dots, \Sigma_n$ such that for each  $0\leq i\leq n$,
\begin{itemize}
\item for each rule $H \leftarrow B_1, \dots , B_k, \lnot B_{k+1}, \dots , \lnot B_m$ in $\cR$, if the predicate of $H$ belongs to $\Sigma_i$, then all predicates of $B_1,\ldots,B_k$ belong to $\Sigma_{0}\cup\dots \cup \Sigma_i$ and all predicates of $B_{k+1},\ldots, B_m$ belong to $\Sigma_{0}\cup\dots \cup\Sigma_{i-1}$.
\end{itemize}
For SKBs, we begin from a more abstract definition because we want to handle the interaction between rules and shapes separately from the specifics of their semantics. Then we approximate it with a sufficient syntactic criterion. For simplicity, we only consider SKBs $(\cG,\cR,\cS)$ such that $\cG$ contains the fact $adom(c, c)$ for each $c\in\dom(\cG) \cup \dom(\cR)$, where $adom$ is a reserved graph predicate not used in $\cR$ or $\cS$. 

For a rule-set $\cR$, a schema $\cS$, and a sequence $\Sigma_0,\ldots,\Sigma_n$ that partitions $\gprednames\cup\prednames_\cR\cup\shapenames_\cS$, we let $\cR_i$ be the set of rules from $\cR$ with head predicates in  $\Sigma_i\setminus\sprednames$, and $\cS_i$ the set of shape declarations from  $\cS$ that define a shape name from $\Sigma_i$. From now on we always assume that $adom\in\Sigma_0$.

\begin{definition}\label{def:layering}
A sequence $\Sigma_0, \Sigma_1, \dots, \Sigma_n$
that partitions $\gprednames\cup\prednames_\cR\cup\shapenames_\cS$ is a \emph{layering of a rule-set $\cR$} if 
\begin{itemize}
\item $\prednames_{\cR_i} \subseteq \Sigma_0\cup \dots \cup \Sigma_{i-1}\cup (\Sigma_i\setminus\shapenames)$ for all $0 \leq i \leq n$;

\item for every data graph $\cG$ over $\Sigma_0$ there is at most one $\cJ$ over $\Sigma_0\setminus \shapenames$ with  $\cJ\in\sem{\cG\cup\cR_0}$;  

\item for all $0 < i \leq n$, for every $\cI$ over 
$\Sigma_0 \cup \dots \cup \Sigma_{i-1}$ and data graph $\cG$ over $\Sigma_i$ there is at most one $\cJ$ over $\Sigma_i \setminus \shapenames$ such that $\cI \cup \cJ \in \sem{\cI \cup \cG \cup \cR_i}$.
\end{itemize}
It is a \emph{poly-time layering} of $\cR$ if, in each case, $\cJ$ is computable in polynomial time from $\cG$ (resp., $\cI$ and $\cG$).

Similarly, $\Sigma_0, \Sigma_1, \dots, \Sigma_n$ is a \emph{layering of a schema $\cS$} if
\begin{itemize}
\item  $\prednames_{\cS_i} \subseteq \Sigma_0, \dots, \Sigma_i$ for all $0 \leq i \leq n$; 
\item for each data graph $\cG$  over $\Sigma_0$ there is at most one $\cE$ over $\Sigma_0\cap \shapenames$ with  $\dom(\cE) \subseteq \dom(\cG)$ and $\cG \cup \cE\in\sem{\cS_0}$; 
\item for all $0 < i \leq n$, for every decorated data graph $\cD$ over 
$\Sigma_0 \cup \dots \cup \Sigma_{i-1}$ 
and data graph $\cG$ over $\Sigma_i$ there is at most one $\cE$ over $\Sigma_i \cap \shapenames$ with
 $\dom(\cE)\subseteq \dom(\cD\cup\cG)$ and 
$\cD|_{\gprednames\cup\sprednames_{\cS_i}} \cup \cG \cup \cE \in \sem{\cS_i}$.
\end{itemize}
It is a \emph{poly-time layering} of $\cS$ if, in each case, $\cE$ is computable in polynomial time from $\cG$ (resp., $\cD$ and $\cG$).

We call $\Sigma_0, \Sigma_1, \dots, \Sigma_n$  a (poly-time) layering of $(\cR,\cS)$ if it is a (poly-time) layering of both $\cR$ and $\cS$. We call a rule-set or a schema \emph{(poly-time) layered} if it has a (poly-time) layering. 
An SKB $\cK=(\cG, \cR,\cS)$ is \emph{(poly-time) layered} if $(\cR,\cS)$ has a (poly-time) layering.
\end{definition}

Definition~\ref{def:layering} captures the intuition that the information in layers $\Sigma_0,\ldots,\Sigma_{i-1}$ is sufficient to determine the information in layer $\Sigma_i$, which is also the intuition behind stratification. However,  there are layered rule-sets that are not stratified.

\begin{example}\label{ex:not-stratified-but-layered}
Consider 
$\cR=\{p \gets \lnot q, \ q \gets \lnot p, \ p \gets q\}$.
$\cR$ is not stratified because $p$ and $q$ refer to each other under negation. However, every extension $\cR'$ of $\cR$ with facts from $\{p,q\}$ has a single stable model: $\{p,q\}$ if $q\in\cR'$  and  $\{p\}$ otherwise.  Hence, $\Sigma_0 = \gprednames \cup \{p, q\}$ is a layering of $\cR$.
\end{example} 

On the other hand, it can be shown that each stratified rule-set is layered, and the same holds for SKBs---under a suitable notion of stratification. The following definition combines the stratification conditions for rules and shapes. In addition, as in Definition~\ref{def:layering}, rules defining predicates from stratum $i$ can use shapes only from strictly lower strata $0,\ldots,i-1$.

\begin{definition}\label{def:sskb}
  A sequence $\Sigma_0, \Sigma_1, \dots, \Sigma_n$ that partitions $\gprednames\cup\prednames_\cR\cup\shapenames_\cS$ is a  \emph{stratification} of $(\cR,\cS)$ if for each $0\leq i\leq n$,
  
  \begin{itemize}
  \item declarations of shape names from $\Sigma_i$ use predicates only from $\Sigma_0 \cup \dots \cup \Sigma_i$,
  and may contain subexpressions of the form $\lnot \psi$ only if either $\psi$ uses no shape names or $\psi=s$ for some  $s \in \Sigma_0 \cup \dots \cup \Sigma_{i-1}$;
  
  \item for each rule $H \leftarrow B_1, \dots , B_k, \lnot B_{k+1}, \dots , \lnot B_m$ if the predicate of $H$ belongs to $\Sigma_i \setminus \sprednames$, then all non-shape predicates of $\{B_1,\ldots,B_k\}$ belong to $\Sigma_{0}\cup \dots \cup \Sigma_i$ and all shape predicates of 
  $\{B_1,\ldots,B_k\}$ and all predicates of $\{B_{k+1},\ldots, B_m\}$ belong to $\Sigma_{0}\cup\dots \cup\Sigma_{i-1}$.
  \end{itemize}
  An SKB $(\cG,\cR,\cS)$ is \emph{stratified} if $(\cR,\cS)$ has a stratification.
\end{definition}

\begin{example}
The motivating example is stratified with rule-set $\{r_1, r_2, r_3, r_4\}$ and not stratified with rule-set $\{r_1, r_2, r_3, r_5\}$. 
The SKBs from Example~\ref{ex:shape-rule-circular-dependency} and Example~\ref{ex:circular} are not stratified because of circular dependencies between shape predicates and graph predicates, while their rule-sets and schemas are all stratified if considered separately. 
\end{example}

\begin{theorem}
\label{thm:strafiedSKBs}
    Every stratified SKB $(\cG,\cR,\cS)$ is layered under the LFP and GFP semantics for $\cS$. Furthermore, every stratification of $(\cR,\cS)$ is a poly-time layering of $(\cR,\cS)$.
\end{theorem}

Stratifications are useful because they are easily computable, unlike layerings.

\begin{proposition}\label{prop:layering-undecidable}
The problem of testing if a given rule-set is layered is undecidable.
\end{proposition}
\nocite{ABLMP22}

We complete this section by showing that poly-time layered SKBs have at most one model and there is a poly-time algorithm that finds a model if there is one.

A \emph{layer decomposition} for an SKB $(\cG,\cR,\cS)$ and a layering $\Sigma_0, \dots, \Sigma_n$ of $(\cR,\cS)$ consists of interpretations
\[\cJ_i \textrm{ over } \Sigma_i\setminus\shapenames \quad \text{ and } \quad \cE_i \text{ over } \Sigma_i\cap\shapenames\]
for $0\leq i \leq n$.
Let $\cI_{i} = \cJ_0\cup\cE_0 \cup \dots \cup \cJ_{i}\cup\cE_{i}$ for $0\leq i \leq n$.
We call $\cJ_0,\cE_0 \dots, \cJ_n, \cE_n$ \emph{compatible} if 
\begin{itemize}

\item  $\cJ_0\in\sem{\cG|_{\Sigma_0}\cup\cR_0}$, 

\item $\cJ_0|_{\gprednames} \cup \cE_0 \in \sem{\cS_0}$,

 \item $\cI_{i-1} \cup \cJ_i \in \sem{\cI_{i-1} \cup \cG|_{\Sigma_i} \cup \cR_i}$ for all $0 < i \leq n$,
 
\item 
$\cI_{i-1}|_{\gprednames\cup\shapenames_{\cS_i}}\cup\cJ_i|_{\gprednames} \cup \cE_i \in \sem{\cS_i}$
for all $0 < i \leq n$.
\end{itemize}
We say that $\cJ_0,\cE_0 \dots, \cJ_n, \cE_n$ \emph{yields} the interpretation $\cI_n$.

\begin{lemma}\label{lem:layering-vs-models}
Fix a layered SKB $\cK=(\cG,\cR,\cS)$ and a  layering of $(\cR,\cS)$. If $\cR$ contains no  denial constraints and no rules with shape names in the head, and $\cS$ contains no target declarations,  then each compatible layer decomposition yields a model of $\cK$ and each model of $\cK$ is yielded by a compatible layer decomposition.
\end{lemma}

\begin{lemma}
\label{lem:filters}
Let $(\cG,\cR,\cS)$ be an SKB, $\cR'$  the set of rules from $\cR$ with non-shape predicates in heads, and $\cS'$ the set of shape  declarations from $\cS$. An interpretation is a model of $(\cG,\cR,\cS)$ iff it is a model of $(\cG,\cR',\cS')$ and satisfies each rule from $\cR\setminus\cR'$ and each target declaration from $\cS$. 
\end{lemma}

\begin{theorem}\label{theo:layering-ptime}
Assume that $(\cR,\cS)$ has a poly-time layering. Then, for every data graph $\cG$, the SKB $(\cG, \cR,\cS)$ has at most one model, and there is a polynomial-time algorithm that inputs $\cG$ and constructs the model of $(\cG, \cR,\cS)$ if it exists.
\end{theorem}


\newcommand{\ourImplementation}{shaWell+rules\xspace}

\section{
Proof-of-Concept 
Implementation}
\label{sec:implementation}


We built a proof-of-concept implementation of validation for \emph{stratified SKBs} with SHACL shapes. 
Exploration of optimised implementations supporting general SKBs is left for future work.
The primary aim of our implementation is to demonstrate the feasibility of SKB validation in some nontrivial scenarios. As SHACL rules are under construction, 
there are no competing implementations we could compare against. 
We do provide a starter dataset for benchmarks, but we neither claim nor hope that it captures future workloads.
All sources are publicly available
\cite{shawellrules}, along with all the experimental data and scripts to recreate the visualisations.

Let us give a high-level overview of the implementation. 
We assume that data is stored in a triple store, accessible via a SPARQL endpoint. 
The core component is the translation of the SHACL schema $\cS$ and rule-set $\cR$ into logic programs $P_{\mathcal{S}}$ and $P_{\mathcal{R}}$. Having two separate programs enables using different semantics,
e.g., $\mathsf{LFP}$ for $P_{\mathcal{S}}$ and $\mathsf{SMS}$ for $P_{\mathcal{R}}$.
The two components interact: the models of $P_{\mathcal{R}}$ depend on the current set of shape assignments and can extend the graph. This in turn affects the models of $P_{\mathcal{S}}$, since the validation depends on the state of the graph.
We implement the stratified setting: 
at each stratum, we first execute all rules in $P_{\mathcal{R}}$, then those in $P_{\mathcal{S}}$. %
At the final stratum, we accept iff all targets (including ones derived by $P_{\mathcal{R}}$) are satisfied.


\begin{figure}[t]
  \centering
%
\def\runtimeData{%
    1D    /  11.794 /  1.888 /  0.793 / -3    / 2.2,
    2D    /  18.272 /  3.312 /  1.451 /  0    / 2.2,
    4D    /  30.695 /  6.019 /  2.645 /  0    / 2.2,
    8D    /  57.084 / 12.207 /  5.986 /  0    / 2.2,
    10D   /  70.115 / 15.580 /  8.049 /  0    / 2.2,
    12D   /  83.984 / 19.319 / 10.583 /  0    / 2.2,
    14D   /  97.819 / 23.144 / 13.218 /  0    / 2.2,
    16D   / 113.273 / 26.671 / 16.033 /  0    / 2.2,
    18D   / 127.065 / 30.818 / 19.008 /  0    / 2.2,
    20D   / 140.873 / 31.776 / 18.862 /  0    / 2.2%
}%
%
\begin{tikzpicture}[x=0.043cm, y=0.0305cm, font=\footnotesize,
    line join=round, line cap=round]
  \definecolor{runtimeGreen}{HTML}{008300}
  \definecolor{runtimeGrid}{HTML}{E1E0D9}
  \definecolor{runtimeAxis}{HTML}{8A8981}

  \foreach \rtName/\rtSize/\rtMean/\rtStd/\rtRight/\rtUp [count=\i] in \runtimeData {
    \coordinate (mean-\i)  at (\rtSize, \rtMean);
    \coordinate (upper-\i) at (\rtSize, {\rtMean + \rtStd});
    \coordinate (lower-\i) at (\rtSize, {\rtMean - \rtStd});
    \xdef\runtimeRows{\i}
  }

  \foreach \s in {20,40,60}
    \draw[runtimeGrid, line width=0.4pt] (0,\s) -- (155,\s);
  \foreach \t in {20,40,...,140}
    \draw[runtimeGrid, line width=0.4pt] (\t,0) -- (\t,70);
  \foreach \s in {0,20,40,60}
    \draw[runtimeAxis, line width=0.4pt] (0,\s) -- ++(-2pt,0)
      node[left, inner sep=1.5pt, text=black] {\s};
  \foreach \t in {20,40,...,140}
    \draw[runtimeAxis, line width=0.4pt] (\t,0) -- ++(0,-2pt)
      node[below, inner sep=1.5pt, text=black] {\t k};

  \fill[runtimeGreen, fill opacity=0.15] (upper-1)
    \foreach \i in {2,...,\runtimeRows} { -- (upper-\i) }
    \foreach \i in {\runtimeRows,...,1} { -- (lower-\i) } -- cycle;
  \draw[runtimeGreen!50, line width=0.4pt] (upper-1)
    \foreach \i in {2,...,\runtimeRows} { -- (upper-\i) };
  \draw[runtimeGreen!50, line width=0.4pt] (lower-1)
    \foreach \i in {2,...,\runtimeRows} { -- (lower-\i) };

  \draw[runtimeAxis, line width=0.5pt] (0,70) -- (0,0) -- (155,0);

  \draw[runtimeGreen, line width=1pt] (mean-1)
    \foreach \i in {2,...,\runtimeRows} { -- (mean-\i) };
  \foreach \rtName/\rtSize/\rtMean/\rtStd/\rtRight/\rtUp [count=\i] in \runtimeData {
    \fill[runtimeGreen] (mean-\i) circle[radius=1.4pt];
    \node[anchor=south, inner sep=0pt, font=\scriptsize,
      xshift=\rtRight pt, yshift=\rtUp pt] at (mean-\i) {\rtName};
  }

  \node[rotate=90, anchor=south, inner sep=0pt] at ([xshift=-17pt]0,35)
    {runtime [s]};
  \node[anchor=north, inner sep=0pt] at ([yshift=-14pt]77.5,0)
    {input size (triples)};
\end{tikzpicture}
    \vspace*{-.7em}
  \caption{Runtime at increasing scales. The dark green segmented line shows the mean and the light green area shows the $\pm$ 1 standard deviation interval. At scale 20D, 6 timed-out runs are excluded.
  }
  \label{fig:total-runtimes-aggregate}
\end{figure}
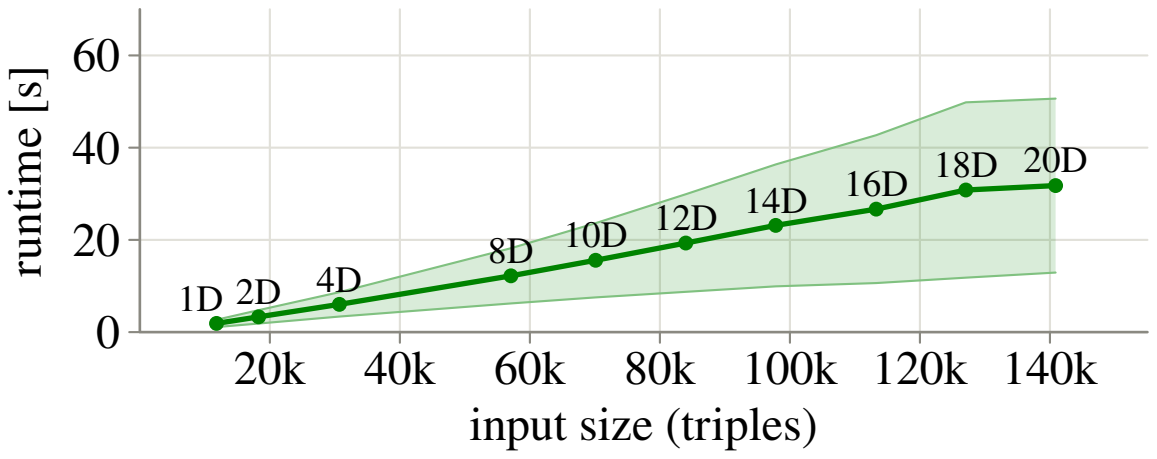

We perform a small experimental study on commodity hardware and moderately sized instances. 
The dataset was created using LUBM~\cite{DBLP:journals/ws/GuoPH05}, at 
10 scales (1D to 20D in \Cref{tab:totals-aggregate} and \Cref{fig:total-runtimes-aggregate}) ranging from 12K to 141K triples and from 1 to 20 departments. We then created 19 different stratified SKBs with 2--4 strata (and one non-stratified, included in the repository, but not used in the experiments).
Each of these 19 SKBs was used to validate the data 5 times at each of the 10 scales, giving 95 runs per scale.
We set a timeout of 90 seconds for each run.
The tests were performed on a ThinkPad X13 Gen 5 with 32GB RAM, 
an Intel Core Ultra 7 155U CPU, under Ubuntu 26.04, kernel version 6.11.0-17. The OS and data were running on an SSD. Data was stored using GraphDB, version 10.2.1. 

\Cref{tab:totals-aggregate} lists the aggregated results for the 10 data scales. We list the timeouts (TOs) for each data scale. In the corresponding plot shown in  Fig.~\ref{fig:total-runtimes-aggregate} it is visible that the mean runtime scales linearly with the data size. 




\section{Related Work}
\label{sec:relatedwork}

Our semantics is inspired by \cite{rosati2005safe,rosati2006dllog}, which combines rules and description logics, extended by~\citet{motik2010reconciling}, where DL predicates use open-world semantics and Datalog predicates use 
LFP or 
SMS.
\textsc{DL+log}~\cite{rosati2006dllog} focuses on decidability, since DLs can introduce 
nulls that force infinite models. Its tractable fragment, \emph{DL-Lite}~\cite{calvanese2007dllite}, stays in \ptime{} via fixpoint iteration and may resemble our \emph{monotone} fragment, although DL-Lite allows nulls while
we allow paths and counting.
\citet{motik2010reconciling} show that \ptime{} data complexity in both the DL and rule components carries over to the combination, unlike in our setting, where 
intractability can arise not only from shapes and rules alone, but also from interactions between them.

\begin{table}[t]
  \centering

\setlength{\tabcolsep}{3pt}
  
  \small
\begin{tabular}{lrrrrrrrrrr}
\toprule
& 1D & 2D & 4D & 8D & 10D & 12D & 14D & 16D & 18D & 20D \\

\midrule

Mean & 1.9 & 3.3 & 6.0 & 12.2 & 15.6 & 19.3 & 23.1 & 26.7 & 30.8 & 31.8 \\
Max & 4.5 &	7.9 & 13.3 & 24.9 & 31.2 & 41.2 & 51.5 & 63.1 & 73.7 & 83.6 \\
Min & 0.5 &	0.9 & 1.6 & 3.0 & 3.7 & 4.3 & 5.0 & 5.9 & 6.5 & 7.2 \\
Std & 0.8 &  	1.5 	& 2.6 	& 6.0 	& 8.0 	& 10.6&  	13.2 	& 16.0 & 	19.0 	& 18.9 \\
\midrule
TOs & 0 & 0 & 0 & 0 & 0 & 0 & 0  & 0  & 0  & 6 \\ 
\bottomrule
\end{tabular}
  \vspace*{-.5em}
  \caption{Runtimes in seconds over increasing data scales.}
  \label{tab:totals-aggregate}
    \vspace*{-1.5em}
\end{table}


A separate line of work~\cite{eiter2008combining}, combines answer-set programming with description logics 
through \emph{dl-programs}. There, DL and LP predicates stay in separate namespaces, connected only through designated dl-atoms that query the DL knowledge base from within a rule body. Rosati argues \textsc{DL+log} integrates more tightly, since a single predicate can appear directly in both a DL axiom and a rule, with no such query wrapper~\cite{rosati2006dllog}, as in our setting. 


Other lines of work~\cite{Savkovic2019,Ke2024,Oudshoorn2026} layer SHACL validation on top of ontology reasoning, resembling a two-layer instance of our layering.

In logic programming, co-inductive logic programming (CLP)~\cite{simon2006coinductive} let some predicates be evaluated under GFP while others stay under LFP, though this happens within Prolog's SLD resolution rather than in a model-theoretic setting. This split resembles our monotone fragment, where shapes use $\mathsf{GFP}$ and rules use $\mathsf{LFP}$, but the languages differ: CLP works over a restricted, rule-based fragment of Prolog, whereas
SKBs can also express counting,
which has no direct analogue in CLP.

Justification Theory, introduced by~\citet{denecker2015justification}, is a general framework to define the semantics of rule languages. Its \emph{nested} extension~\cite{marynissen2022nested} allows justification systems (e.g., logic programs) to be composed through nesting, capturing richer classes of logics and different combinations of semantics. These compositions follow the structure of shaped knowledge bases that combine shapes and rules. Our treatment of shape atoms is not directly expressible in (nested) justification systems. 


\section{Conclusion and Future Work}
\label{sec:conclusions}
We introduce shaped knowledge bases (SKBs), in which Datalog-style rules and SHACL-like shapes are interpreted jointly: rules may query shape membership, while shapes may depend on rule-derived facts. 
SKBs combine different semantics for rule-sets and schemas:
a shape-aware
reduct
combines stable-model semantics for rules with SuMS, LFP, or GFP semantics for shapes.
The validity is $\np$-complete in data complexity and $\nexptime$-complete in combined complexity, dropping to $\np^\np$-complete for bounded predicate arities.
To recover tractability in data complexity, we identify a \emph{monotone} syntactic fragment, and we define semantic layering and identify
conditions
under which a joint interpretation is unique and computable layer by layer. 
We provide a proof-of-concept implementation and show that for simple SKBs it scales linearly on a generated dataset.
Future work will investigate theoretical extensions and the practical evaluation of SKBs. We aim to identify syntactic fragments beyond stratification that still guarantee model existence, uniqueness, or tractable validity, and study alternative rule and shape semantics.
Another question is whether SKB evaluation under data updates can be done more efficiently than by revalidating from scratch, using incremental maintenance of validation results.


\section{Acknowledgments}


This work was initiated during Dagstuhl Seminar 24102: \emph{Shapes in Graph
Data: Theory and Implementation}. It was funded by 
SHAKIGRA: Shaping Knowledge and Interoperable Graphs, code: PID2024-157010OB-I00 from the Spanish Research Agency, project SEK-25-GRU-GIC-24-089 from Asturias Regional research Plan and COST Action CA23147 GOBLIN (Labra Gayo and Tomaszuk);
the Vienna Science and Technology Fund (WWTF) [10.47379/ICT2201] (Ahmetaj);
Poland's NCN grant 2018/30/E/ST6/00042 (Murlak), the Austrian Science Fund (FWF)  project 10.55776/COE12  (\v{S}imkus);
and partially supported by the Province of Bolzano and FWF through project OnTeGra (DOI 10.55776/PIN8884924, Savkovi\'c).

\bibliography{references}

\ifExtended
\clearpage

 \appendix

\section{Motivating Use Cases and Semantic Requirements}
\label{app:design-requirements}

The SHACL Working Group organizes its work by opening issues, discussing
them, and proposing solutions.\footnote{\url{https://github.com/w3c/data-shapes/issues}} We carefully analyzed all issues
concerning rules and their use cases, focusing in particular on their
connection with shapes, and distilled from them the three use cases below
that directly motivate the semantic problem studied in this paper.

The issues cover a broad range of applications, including
data repair, normalization, graph transformation, provenance, and rule-set
management. Their common thread relevant to this paper is the joint interpretation of
recursive rules and SHACL-like shapes, where rules may query shape membership
and shapes may depend on rule-derived graph facts.

\paragraph{UC1: Recursive relation derivation and closure.}
Rules should support multi-step derivations of technical and domain-specific
relations, including inverse, symmetric, transitive, and
property-chain-like dependencies.\footnote{\url{https://github.com/w3c/data-shapes/issues/355}}
The SHACL Rules discussion also explicitly considers controlled transitive
closure\footnote{\url{https://github.com/w3c/data-shapes/issues/351}}
and general Datalog-style recursion.\footnote{\url{https://github.com/w3c/data-shapes/issues/348}}
These cases require a declarative semantics in which derived facts can
participate in subsequent rule applications until a stable result is reached.
They directly motivate the recursive rule component of shaped knowledge bases.

\paragraph{UC2: Domain model completion and validation over derived facts.}
Rules should complete a partial domain model by deriving statements that are
logically implied but absent from the input graph.\footnote{\url{https://github.com/w3c/data-shapes/issues/343}}
A typical workflow repeatedly applies rules until no further facts can be
derived and subsequently validates the completed graph against SHACL shapes.
The derived facts may be used only during validation and need not be persisted.
This use case requires shapes to be interpreted over both input facts and
rule-derived facts, rather than only over the original data graph.

\paragraph{UC3: Shape-guided rule application.}
Rule application should be conditionable on classifications or validation
results expressed by named shapes.\footnote{\url{https://github.com/w3c/data-shapes/issues/341}}
For example, whether a property should be derived may depend on whether a node
satisfies another structural condition represented as a shape. Shape membership,
therefore, becomes information that can be queried in rule bodies. Together
with UC2, this yields dependencies in both directions: rules may depend on
shape membership, while shapes may depend on predicates produced by rules.
Such dependencies may form cycles that cannot, in general, be evaluated by a
fixed pipeline that first completes one formalism and then evaluates the other.

\subsection{Semantic Requirements}
\label{sec:shacl-rules-requirements}

The use cases above lead to four requirements that directly correspond to the
formal contributions of this paper.

\paragraph{R1: Recursive rule evaluation.}
The framework should support recursive and multi-step derivations, including
transitive closure and Datalog-style recursion. The meaning of a rule set
should not depend on an implementation-specific order of rule application.

\paragraph{R2: Bidirectional rule--shape interaction.}
Rules should be able to query shape membership, and shapes should be evaluated
over graph facts derived by rules. Both kinds of information should therefore
belong to a common interpretation rather than being computed by two isolated
semantic components.

\paragraph{R3: Semantics for cyclic dependencies.}
The framework should assign a precise meaning to combinations in which graph
predicates and shape predicates depend on one another cyclically. It should
also make explicit that such combinations may admit no model, one model, or
multiple models, rather than implicitly assuming that every rule--shape
combination has a unique result.

\paragraph{R4: Predictable evaluation fragments.}
The general framework should be complemented by identifiable fragments in
which joint rule--shape evaluation is deterministic or computationally
tractable. Such fragments are needed for applications that require predictable
results and evaluation strategies, while the general semantics should remain
available for combinations with unrestricted interactions.

Requirements R1--R3 are addressed by the general semantics of shaped knowledge
bases. An SKB provides a joint interpretation of rule predicates and shape
predicates, while the shape-aware Gelfond--Lifschitz reduct combines stable-model
semantics for rules with the selected semantics for recursive shapes. Requirement
R4 motivates the layered and $\ptime$-layered fragments developed in this paper.
In particular, layering provides the uniqueness of an existing joint interpretation,
while $\ptime$-layering supports its sequential computation in polynomial time
with respect to the input graph. Stratified SKBs constitute a syntactically
recognizable special case of this well-behaved fragment.

\begin{table}[t]
\centering
\small
\setlength{\tabcolsep}{6pt}
\begin{tabular}{lcccc}
\toprule
\textbf{Use case}
& \textbf{R1}
& \textbf{R2}
& \textbf{R3}
& \textbf{R4} \\
\midrule
UC1: Recursive relation derivation
& \checkmark
&
&
& \checkmark \\

UC2: Domain model completion
& \checkmark
& \checkmark
&
& \checkmark \\

UC3: Shape-guided rule application
&
& \checkmark
& \checkmark
& \checkmark \\
\bottomrule
\end{tabular}

\caption{Traceability between the motivating use cases and semantic requirements.}
\label{tab:uc-req-traceability}
\end{table}

\bigskip
\section{Shape Reduct for Shaped Knowledge Bases}

In the paper, we focus on stable model semantics for the rule component and combine the treatment of shape atoms with the usual  Gelfond--Lifschitz reduct in a single definition, namely in Definition~\ref{def:semantics-reduct}. We now separate the treatment of shape atoms from the semantics of the rule-set, and thus obtaining a definition that is independent of the particular semantics chosen for the resulting rule-set. 

We propose the notion of a \emph{shape reduct}, which roughly speaking, applies only the reduction steps from Definition~\ref{def:semantics-reduct} that concern shape names, resulting in \new{a} standard ground rule-set without shape names. Crucially, negated atoms over non-shape predicates are left unchanged and are handled subsequently by the chosen rule semantics.

\begin{definition}[Shape Reduct] \label{def:shape-reduct}
Let $\cR$ be a rule-set and let $\cI_S$ be a set of ground shape atoms. The \emph{shape reduct} of $\cR$ with respect to $\cI_S$,
is obtained from
$\ground(\cR,\dom(\cR))$ as follows:
\begin{enumerate}
\item delete every rule whose body contains a shape atom $s(t)$ with $s(t)\notin\cI_S$;
\item delete every rule whose body contains a negated shape atom $\lnot s(t)$ with $s(t)\in\cI_S$;
\item delete every rule whose head is a shape atom $s(t)$ with $s(t)\in\cI_S$;
\item in the remaining rules, delete all shape atoms and negated shape atoms (rules with shape atoms in the head turn into denial constraints).
\end{enumerate} For an arbitrary interpretation $\cI$, the shape reduct of $\cR$ with respect to $\cI$ is the shape reduct of $\cR$ with respect to $\cI_\sprednames$. 
\end{definition}

The shape reduct 
is an ordinary ground rule-set without shape predicates. It may still contain default negated atoms over
non-shape predicates, as well as denial constraints.

Let $\mathsf{X}$ be a semantics for schemas and let $\mathsf{Y}$ be a semantics for ordinary ground rule-sets with default negation and denial constraints. As in the body of the paper, we denote by
$\sem{\cS}_{\mathsf{X}}$ the set of decorated data graphs that conform
to a schema $\cS$ under $\mathsf{X}$. For an ordinary ground rule-set
$\cP$, we denote the set of its $\mathsf{Y}$-models by
$\sem{\cP}_{\mathsf{Y}}$. 
\begin{definition}\label{def:generic-SKB}
Let $\mathsf X$ be a semantics for schemas and let $\mathsf Y$ be a semantics for ordinary ground rule-sets. 
Let $\cI$ be an interpretation and let $\cR'$ be the shape reduct of $\cR \cup \cG$ with respect to $\cI$. 
Then, $\cI$ is an
$(\mathsf X,\mathsf Y)$-model of
$\cK=(\cG,\cR,\cS)$ if 
\[\cI|_{\gprednames\cup\sprednames}
  \in \sem{\cS}_{\mathsf{X}} \quad \text{ and }  \quad 
  \cI|_{\prednames\setminus\sprednames}
  \in \sem{\cR'}_{\mathsf{Y}}.\]
The SKB $\cK$ is $(\mathsf X,\mathsf Y)$-valid if it has an
$(\mathsf X,\mathsf Y)$-model.
\end{definition}

Intuitively, the shape semantics $\mathsf{X}$ determines whether the proposed decoration conforms to the schema. The restriction to the shape names of this decoration is then used to evaluate and remove the shape atoms from the rule-set and then, the rule semantics $\mathsf{Y}$ is applied to the resulting ordinary ground rule-set obtained. The two semantics are chosen independently.

We next show that, when $\mathsf{Y}$ is the stable model semantics, Definition \ref{def:generic-SKB} coincides with Definition~\ref{def:skb} in the paper. But first, we recall the definition of the Gelfond--Lifschitz reduct and stable model semantics.

\begin{definition}\label{def:GLreduct}
Assume a rule-set $\cR$ and an interpretation $\cI$ over $\prednames\setminus\sprednames$. The \emph{Gelfond--Lifschitz reduct $\cR^{\cI}$ of $\cR$ \mbox{w.r.t.} $\cI$} is the ground positive rule-set obtained from $\ground(\cR, \dom(\cR))$ by the following steps: \begin{enumerate}
\item delete every rule whose body contains a negated atom $\lnot p(\tup{t})$ with $p(\tup{t})\in \cI$; 
\item in the remaining rules, delete all negated atoms.
\end{enumerate} 
The interpretation $\cI$ is a \emph{stable model} of $\cR$ if it is a minimal model of $\cR^{\cI}$. We denote the set of stable models of $\cR$ by $\sem{\cR}_{\mathsf{SM}}$.
\end{definition}

\begin{proposition}
\label{prop:generic-stable-correspondence}
For every
$\mathsf{X}\in\{\mathsf{SuMS},\mathsf{LFP},\mathsf{GFP}\}$, an
interpretation $\cI$ is an $(\mathsf{X},\mathsf{SM})$-model of an SKB
$\cK$ according to Definition~\ref{def:generic-SKB} if and only
if it is an $\mathsf{X}$-model of $\cK$ according to
Definition~\ref{def:skb}.
\end{proposition}

\begin{proof}
Let $\cR'$ be the shape reduct of $\cR\cup\cG$ with respect to $\cI$, and let $\cI_N=\cI|_{\prednames\setminus\sprednames}$.
Applying the GL reduct to $\cR'$ with respect
to $\cI_N$ yields precisely the shape-aware reduct
$(\cR\cup\cG)^{\cI}$ from
Definition~\ref{def:semantics-reduct}. Indeed, the shape reduct performs exactly the reduction steps concerning shape names, while GL reduct performs the remaining steps to treat the negated non-shape atoms.

It follows that $\cI_N$ is a stable model of $\cR'$ iff it is a minimal model of $(\cR\cup\cG)^{\cI}$, which holds
iff $\cI$ is a shape-aware stable model of
$\cR\cup\cG$. Since the schema condition is identical in
Definitions~\ref{def:generic-SKB} and~\ref{def:skb}, the claim follows.
\end{proof}

\section{Proofs for Complexity of Validation}
\label{app:complexity-proofs}

\bigskip
\noindent \textbf{Proof of Theorem \ref{thm:model-existence}:}
\textit{For every $\mathsf{X} \in \{\mathsf{SuMS},\mathsf{LFP},\mathsf{GFP}\}$,  $\mathsf{X}$-validity of SKBs is $\np$-complete in data complexity and
$\nexptime$-complete in combined complexity. Moreover, if predicate arities are bounded by a constant, the data complexity remains $\np$-complete,  but the combined complexity drops to $\np^\np$-complete.}

\begin{proof}
All lower bounds already hold when the schema is empty by straightforward reductions from Datalog  with default negation. The standard complexity bounds for stable model existence give
$\nexptime$-hardness in combined complexity, $\np^\np$-hardness in combined complexity under bounded predicate arities \cite{DBLP:journals/amai/EiterFFW07}, and $\np$-hardness in data complexity \cite{Schlipf95,DantsinEGV01}. For the latter,  hardness already holds when the varying database contains only predicates of arity at most two.

For the upper bounds, nondeterministically guess a candidate interpretation $\cI$ and verify that $\cI$ satisfies the two conditions, namely
$\cI|_{\gprednames\cup\sprednames}\in\sem{\cS}_{\mathsf X}$ and $\cI\in\sem{\cR\cup\cG}$.
The first condition is checkable in polynomial time for every  $\mathsf X\in\{\mathsf{SuMS},\mathsf{LFP},\mathsf{GFP}\}$.
For data complexity, the rule-set and schema are fixed, so $\cI$ and the grounding of the reduct have polynomial size. Its least model can therefore be computed in polynomial time, yielding membership in $\np$. For unrestricted combined complexity, $\cI$ and the grounding may be exponential. A nondeterministic algorithm guesses an exponentially large candidate interpretation and computes the least model in exponential time, giving membership in $\nexptime$.

Finally, for the case where the predicate arities are bounded by a constant, the set of
possible ground atoms is polynomial, and hence $\cI$ has polynomial size. However, the full grounding may still be exponential because rules may contain an
unbounded number of variables. It was shown in~\cite{DBLP:journals/amai/EiterFFW07} (see the proof of Lemma~2) that whether a guessed interpretation is a stable model can be verified without explicitly constructing the potentially exponential grounding. Instead, satisfaction of the reduct and foundedness of the atoms in $\cI$ can be checked in polynomial time with an $\np$ oracle. The argument extends to our shape-aware reduct since it only requires the additional checks regarding the shape atoms in the guessed $\cI$. Hence, the second condition can be verified in polynomial time with an $\np$ oracle, which together with the polynomial check of the first condition and the initial nondeterministic guess yield the membership in $\np^\np$.
\end{proof}

\bigskip
\noindent \textbf{Proof of Proposition \ref{prop:np-encodings}:}
\textit{
\new{Let $\mathsf X\in\{\mathsf{LFP},\mathsf{GFP}\}$. For each of the conditions (a)--(f) in Definition~\ref{def:definite-fragment}, there is a rule-set $\cR$ and a schema $\cS$ (using only shape expressions of the form $\exists r.\top$, $\lnot \exists r.\top$, and $r\equiv s$) such that 
$\cR$ and $\cS$
satisfy the remaining \new{five} conditions in Definition~\ref{def:definite-fragment} and the problem of deciding $\mathsf X$-validity of $(\cG,\cR,\cS)$ for a given data graph $\cG$ is $\np$-hard. }
}

\begin{proof}
For \new{cases (b)--(f)}, we provide a reduction from the classical $3$-colorability problem. \new{Case (a) follows from known results.} In each \new{of these cases}, we encode an input graph $G=(V,E)$
as the set of facts
\[
\cG=\{\mathit{vertex}(v,v) \mid v\in V\}\cup\{\mathit{edge}(v,w) \mid (v,w)\in E\}.
\]

In the following we present the encoding for each of the cases such that schema and rules are fixed, hence the reduction is in the data complexity.

\medskip
\noindent\textbf{Allowing $\lnot$ in rules (a).}
\new{This case follows from known results. If the schema is empty, our semantics is the stable model semantics of $\cR\cup\cG$ (see also the proof of Theorem~\ref{thm:model-existence}).
Deciding if a stable model exists is $\np$-hard already for a fixed rule-set with negation and no denial constraints, over an input database with predicates of arity at most two~\cite{Schlipf95,DantsinEGV01}.
Such an SKB satisfies all conditions of Definition~\ref{def:definite-fragment} except (a).}

\medskip
\noindent\textbf{Denial constraints (b).} We consider the following rules:
\begin{align*}
&\mathit{red}(X,X)\gets \mathtt{s_R}(X),\quad
\mathit{blue}(X,X)\gets \mathtt{s_B}(X),\\
&\mathit{green}(X,X)\gets \mathtt{s_G}(X),\\
&\mathit{colored}(X,X)\gets \mathtt{s_R}(X),\quad
\mathit{colored}(X,X)\gets \mathtt{s_B}(X),\\
&\mathit{colored}(X,X)\gets \mathtt{s_G}(X),\\
&\bot\gets \mathtt{s_R}(X),\mathtt{s_B}(X),\
\bot\gets \mathtt{s_R}(X),\mathtt{s_G}(X),\\
&\bot\gets \mathtt{s_B}(X),\mathtt{s_G}(X),\\
&\bot\gets \mathit{edge}(X,Y),\mathtt{s_R}(X),\mathtt{s_R}(Y), \\
& \bot\gets \mathit{edge}(X,Y),\mathtt{s_B}(X),\mathtt{s_B}(Y),\\
&\bot\gets \mathit{edge}(X,Y),\mathtt{s_G}(X),\mathtt{s_G}(Y),
\end{align*}
and schema:
\begin{align*}
&\shdef{\mathtt{s_R}}=\exists\,\mathit{red}.\top,\\
&\shdef{\mathtt{s_B}}=\exists\,\mathit{blue}.\top,\\
&\shdef{\mathtt{s_G}}=\exists\,\mathit{green}.\top,\\
&\shdef{\mathtt{s_\exists}}=\exists\,\mathit{colored}.\top,\quad
\shtarget{\mathtt{s_\exists}}=\exists\,\mathit{vertex}.\top.
\end{align*}
We observe that we have no shape in the head of a rule, and the only target mentions $\mathit{vertex}$, which also never occurs in a head.
Furthermore, no shape references another shape, so
the $\mathsf{LFP}$ and $\mathsf{GFP}$ models coincide.

\emph{($\Leftarrow$)} Assume a proper coloring $c:V\to\{R,B,G\}$.
We define $\cI=\cG\cup\{\mathit{s_{c(v)}}(v):v\in V\}\cup\{\mathit{col}_{c(v)}(v,v):v\in V\}\cup\{\mathit{colored}(v,v):v\in V\}\cup\{\mathtt{s_\exists}(v):v\in V\}$ (writing $\mathit{col}_R=\mathit{red}$, etc.).
It is not hard to observe that $\cI$ is a model of $\cK$: every positive rule and every denial is satisfied, and the shape and target definitions are satisfied as well, so $\cI$ is a model.\iovka{Shouldn't it also be a minimal model?}

\emph{($\Rightarrow$)} Let $\cI$ be a model. 
From the target definition, $\mathtt{s_\exists}(v)\in\cI$, and thus $\mathit{colored}(v,v)\in\cI$, for every $v\in V$.
From the minimality of the reduct we have that at least one of $\mathtt{s_R}(v),\mathtt{s_B}(v),\mathtt{s_G}(v)$ must be the case for every $v$  {($\mathit{colored}$ appears only in rule heads, thus minimality guarantees that every $\mathit{colored}$ fact is justified)}.
At the same time, from the denial rules we observe that each vertex can have at most one color and no two neighbors can have the same color, hence we obtain a proper coloring from $\cI$.
\iovka{I didn't get why you need the $\mathit{red}, \mathit{blue}, \mathit{green}$ predicates. Doesn't it work without them?}

\medskip
\noindent\textbf{Shapes in rule heads (c).} We consider the same positive rules for $\mathit{red}/\mathit{blue}/\mathit{green}/\mathit{colored}$ as in \new{(b)} and the same shape definitions for $\mathtt{s_R},\mathtt{s_B},\mathtt{s_G},\mathtt{s_\exists}$ and the target definition for $\mathtt{s_\exists}$. We replace the denials with rules that have shape atoms in the head, chosen so that those shapes are unsatisfiable. In particular,
\begin{align*}
\mathtt{s_{RB}}(X)&\gets \mathtt{s_R}(X),\mathtt{s_B}(X),\\
\mathtt{s_{RG}}(X)&\gets \mathtt{s_R}(X),\mathtt{s_G}(X), \\
\mathtt{s_{BG}}(X)&\gets \mathtt{s_B}(X),\mathtt{s_G}(X), \\
\mathtt{s_{R\text{-}edge}}(X)&\gets \mathit{edge}(X,Y),\mathtt{s_R}(X),\mathtt{s_R}(Y), \\
\mathtt{s_{B\text{-}edge}}(X)&\gets \mathit{edge}(X,Y),\mathtt{s_B}(X),\mathtt{s_B}(Y), \\
\mathtt{s_{G\text{-}edge}}(X)&\gets \mathit{edge}(X,Y),\mathtt{s_G}(X),\mathtt{s_G}(Y),
\end{align*}
with all six of these fresh shapes declared unsatisfiable. Since shape definitions here are restricted to the form $\exists r.\top$, we simulate unsatisfiability with a fresh predicate $r_{\mathrm{never}}$ that does not occur elsewhere in the rule-set or in $\cG$, so that $\sem{r_{\mathrm{never}}}_{\cD}^v=\emptyset$ for every model $\cD$ and every $v\in\dom(\cD)$:
\begin{align*}
\shdef{\mathtt{s_{RB}}}&=\shdef{\mathtt{s_{RG}}}=\shdef{\mathtt{s_{BG}}}=\exists\, r_{\mathrm{never}}.\top,\\
\shdef{\mathtt{s_{R\text{-}edge}}}&=\shdef{\mathtt{s_{B\text{-}edge}}}=\shdef{\mathtt{s_{G\text{-}edge}}}=\exists\, r_{\mathrm{never}}.\top.
\end{align*}
Since there are no $r_{\mathrm{never}}$ facts anywhere in the rule-set or in $\cG$, none of these six shapes can ever be satisfied at any vertex. Consequently, none of the six rule bodies above may ever be satisfied either. So these six rules play exactly the role the six denials played in \new{(b)}, while putting the relevant shape atom in the head instead of $\bot$.

We observe that the rule-set has no denials and we have no other targets. It is not hard to show, using reasoning similar to \new{(b)}, that this SKB has a model iff the graph has a proper coloring.

\medskip 
\noindent\textbf{Targets with predicates from rule heads (f).} Again, we consider the same positive rules for $\mathit{red}/\mathit{blue}/\mathit{green}/\mathit{colored}$ as in \new{(b)} and the same shape definitions $\mathtt{s_R},\mathtt{s_B},\mathtt{s_G},\mathtt{s_\exists}$ and the target definition for $\mathtt{s_\exists}$. In the following, we explain the mechanism we use to simulate the denials.

For every pair of colors and every edge, we add fresh predicates that collect a possible violation of coloring, as follows:
\begin{align*}
&\mathit{conflict_{RB}}(X,X)\gets \mathtt{s_R}(X),\mathtt{s_B}(X), \\
& \mathit{conflict_{RG}}(X,X)\gets \mathtt{s_R}(X),\mathtt{s_G}(X), \\
& \mathit{conflict_{BG}}(X,X)\gets \mathtt{s_B}(X),\mathtt{s_G}(X),\\
&\mathit{badedge_R}(X,Y)\gets \mathit{edge}(X,Y),\mathtt{s_R}(X),\mathtt{s_R}(Y),\\
&\mathit{badedge_B}(X,Y)\gets \mathit{edge}(X,Y),\mathtt{s_B}(X),\mathtt{s_B}(Y),\\
&\mathit{badedge_G}(X,Y)\gets \mathit{edge}(X,Y),\mathtt{s_G}(X),\mathtt{s_G}(Y).
\end{align*}

Now we make each of those unsatisfiable.
To this end we define a fresh predicate $r_{\mathrm{never}}$ that
obviously does not occur in our rule-set or graph. Hence, for every model $\cD$ of $\cK$, $\sem{r_{\mathrm{never}}}_{\cD}^v=\emptyset$, for every  $v \in \dom(\cD)$.
We use this predicate to declare our six new shapes:

{
\small
\begin{align*}
&\shdef{\mathtt{s_{bad,RB}}}=\exists\, r_{\mathrm{never}}{{.\top}}, \quad \shtarget{\mathtt{s_{bad,RB}}}=\exists\,\mathit{conflict_{RB}}.\top,\\
&\shdef{\mathtt{s_{bad,RG}}}=\exists\, r_{\mathrm{never}}.\top, \quad \shtarget{\mathtt{s_{bad,RG}}}=\exists\,\mathit{conflict_{RG}}.\top,\\
&\shdef{\mathtt{s_{bad,BG}}}=\exists\, r_{\mathrm{never}}.\top, \quad \shtarget{\mathtt{s_{bad,BG}}}=\exists\,\mathit{conflict_{BG}}.\top,\\
&\shdef{\mathtt{s_{bad,R\text{-}edge}}}=\exists\, r_{\mathrm{never}}.\top, \hspace{3pt} \shtarget{\mathtt{s_{bad,R\text{-}edge}}}=\exists\,\mathit{badedge_R}.\top,\\
&\shdef{\mathtt{s_{bad,B\text{-}edge}}}=\exists\, r_{\mathrm{never}}.\top, \hspace{3pt} \shtarget{\mathtt{s_{bad,B\text{-}edge}}}=\exists\,\mathit{badedge_B}.\top,\\
&\shdef{\mathtt{s_{bad,G\text{-}edge}}}=\exists\, r_{\mathrm{never}}.\top, \hspace{3pt} \shtarget{\mathtt{s_{bad,G\text{-}edge}}}=\exists\,\mathit{badedge_G}.\top.
\end{align*}
}

We observe that no rule here has a shape atom as its head, and no denial is used anywhere.

Since  {there are no $r_{\mathrm{never}}$ facts in the graph}, none of these six new shapes can ever be satisfied at any vertex. Hence our SKB admits only models where each of $\mathit{conflict_{RB}},\mathit{conflict_{RG}},\mathit{conflict_{BG}}$ and each of $\mathit{badedge_R},\mathit{badedge_B},\mathit{badedge_G}$ is empty.
From this, proving that this SKB has a model iff the graph admits a proper coloring can be done in the same way as in the other two cases.

\medskip
\noindent\textbf{Allowing $\pi \equiv p$ expressions (e).}
We consider the same positive rules for $\mathit{red}/\mathit{blue}/\mathit{green}/\mathit{colored}$ as in \new{(b)} and the same shape definitions $\mathtt{s_R},\mathtt{s_B},\mathtt{s_G},\mathtt{s_\exists}$ and the target definition for $\mathtt{s_\exists}$.

In addition, we introduce a $\mathit{conflict}$ predicate that collects any incorrectly guessed coloring.

\begin{align*}
\mathit{conflict}(X,Y) &\gets \mathtt{s_R}(X),\mathtt{s_R}(Y),\mathit{edge}(X,Y), \\
\mathit{conflict}(X,Y) &\gets \mathtt{s_B}(X),\mathtt{s_B}(Y),\mathit{edge}(X,Y), \\
\mathit{conflict}(X,Y) &\gets \mathtt{s_G}(X),\mathtt{s_G}(Y),\mathit{edge}(X,Y).
\end{align*}

For the shapes, we define a new shape $\mathtt{s_\bot}$ that fails if there is any conflict. This shape targets every vertex.

\begin{align*}
\shdef{\mathtt{s_\bot}} &= \mathit{conflict} \equiv\mathit{nothing}, \\
\shtarget{\mathtt{s_\bot}} &= \exists\,\mathit{vertex}.\top.
\end{align*}
Here, $\mathit{nothing}$ is a fresh predicate occurring nowhere else, 
similar to $r_{\mathrm{never}}$ in the previous case.
%
Note that we do not need to separately forbid a node from having more than one color: any extra color assigned to a node can only produce additional $\mathit{conflict}$ facts via the rules above, so it can only make $\mathtt{s_\bot}$'s target harder to satisfy, never easier.
We also note that the SKB defined above fits exactly into the required fragment: it is monotone except for one shape using a $\pi\equiv p$ expression.
The rest of the argument can be laid out as in the other cases.

\medskip
\noindent\textbf{Allowing $\lnot$ in shapes (d).}
\new{We use the same rules and shapes as in (e), but we change the definition of $\mathtt{s_\bot}$ as follows:
\[
\shdef{\mathtt{s_\bot}} = \lnot\exists\,\mathit{conflict}.\top, \qquad
\shtarget{\mathtt{s_\bot}} = \exists\,\mathit{vertex}.\top.
\]
So $\mathtt{s_\bot}$ holds at a node exactly when the node has no outgoing $\mathit{conflict}$ edge. This is the same as $\mathit{conflict}\equiv\mathit{nothing}$ in (e).
The negation is applied only to $\exists\,\mathit{conflict}.\top$, which uses no shape names. Hence, the schema is stratified, and the $\mathsf{LFP}$ and $\mathsf{GFP}$ semantics are defined.
The SKB satisfies all conditions of Definition~\ref{def:definite-fragment} except (d), and the rest of the proof is the same as in (e).}

\end{proof}

\bigskip
\noindent \textbf{Proof of Theorem \ref{th:ptime-fragment}:}
\textit{
For monotone SKBs, $\mathsf{X}$-validity is $\ptime$-complete in data complexity and $\exptime$-complete in combined complexity for all $\mathsf{X} \in \{\mathsf{LFP},\mathsf{GFP},\mathsf{SuMS}\}$. Moreover, $\mathsf{GFP}$-validity and $\mathsf{SuMS}$-validity coincide.
}

We  break down the proof into separate subsections for the three semantics of schemas.

\subsection*{LFP semantics}

\paragraph{Notation.} In the following we use a pair $(X,Y)$ to track our computation for the model. Here, $X$ is a set of shape atoms that hold, and $Y$ is a set of predicates using graph and rule-set
signature.
We design a monotonic operator $\Phi$ that takes $(X,Y)$ as input and produces
another pair $(X',Y')$. We are going to show that the largest fix point of the operator $\Phi$, $\cF=(X^*,Y^*)$, is going to be the model of $\cK$ iff $\cK$
is satisfiable. We develop our argument with several lemmas. Below we provide the table of notation of all symbols from the proof.

\begin{table}[t]
\small
\setlength{\tabcolsep}{2pt}
\centering
\begin{tabular}{ll}
\toprule
Symbol & Meaning \\
\midrule
$\mathrm{Sh}$, $\mathrm{Pr}$ & all shape atoms, all predicate atoms \\
$X\subseteq\mathrm{Sh}$ & shape atoms that hold (varies) \\
$Y\subseteq\mathrm{Pr}$ & rule-set atoms (varies) \\
$\cR^X$ & reduct of $\cR$ given $X$ \\
$\beta(X)$ & $\mathrm{lfp}(\cR^X\cup\cG)$, lfp of rule-set $\cR^X$\\
$\delta_Y(Z)$ & $\{s(a):\shdef s=\varphi_s\in\cS,\ a\in\sem{\varphi_s}_{Z\cup Y}\}$, \\
& one application of the shapes, given $Y$\\
$\sigma(Y)$, $\sigma^\vee(Y)$ & $\mathrm{lfp}(\delta_Y)$ and $\mathrm{gfp}(\delta_Y)$ resp.\\
$\Phi,\Phi^\vee$ & $(X,Y)\mapsto(\sigma(Y),\beta(X))$, resp.\ with $\sigma^\vee$ \\
$\cF=(X^*,Y^*)$ & $\mathrm{gfp}(\Phi)$, resp.\ $\cF^\vee$ for $\Phi^\vee$) \\
$\textit{Trg}\subseteq\mathrm{Sh}$ & shape atoms $s(a)$ forced to hold by the targets, \\ & given $\cG$ \\
\bottomrule
\end{tabular}
\caption{Table of symbols used in the lemmas}
\label{tab:table_of_symbols_used_in_the_lemmas}
\end{table}

In Table~\ref{tab:table_of_symbols_used_in_the_lemmas} we summarize all the symbols used.

\paragraph{Monotonic Function.}
We use  $\mathrm{Sh}$ and $\mathrm{Pr}$ to denote the set of all shape atoms and set of all predicate atoms (including graph signature) that one can form using the domain of $\cK$. Then, for a given $X\subseteq\mathrm{Sh}$
we define the (usual) reduct as $\cR^X$. Using that we define the lfp over $\cR$
assuming $X$ as:
\[
\beta(X) := \mathrm{lfp}(\cR^X\cup\cG) \ \in 2^{\mathrm{Pr}}.
\]

Next, for a given $Y\subseteq\mathrm{Pr}$
we define a way to compute a lfp for our shapes.
In the following, we use variable $Z\subseteq\mathrm{Sh}$ as the fix point variable.
First, we define one step computation $\delta_Y$ as
\[
\delta_Y(Z) := \{s(a) \mid  \shdef s=\varphi_s\in\cS,\ a\in\sem{\varphi_s}_{Z\cup Y}\}.
\]
Based on that, we define the lfp for our shapes given $Y$.
\[
\sigma(Y) := \mathrm{lfp}(\delta_Y) \in 2^{\mathrm{Sh}}.
\]

Considering that $\cR$ is positive and thus monotone, we get that
operator $\beta$ is monotone as well (not hard to show).
Similarly, $\sigma$ is also monotone, since $\varphi_s$'s are monotone.

Then, we define $L:=2^{\mathrm{Sh}}\times2^{\mathrm{Pr}}$ as a complete lattice, where $(X_1,Y_1)\le(X_2,Y_2)$ iff $X_1\subseteq X_2$ and $Y_1\subseteq Y_2$. We set  $\textit{top}=(\mathrm{Sh},\mathrm{Pr})$.

Finally, we are ready to define the monotonic operator $\Phi$ over $L$
\[
	\Phi(X,Y) := \big(\sigma(Y),\ \beta(X)\big).
\]
And let $\cF$  be the gfp on $L$
\[
	\cF=(X^*,Y^*) := \mathrm{gfp}(\Phi).
\]

\begin{lemma}
\label{lemma:phi-monotone-sketch}
	$\Phi$ is monotone and $\mathrm{gfp}(\Phi)$ exists.
\end{lemma}
\begin{proof}
	It's not hard to see that if $(X_1,Y_1)\le(X_2,Y_2)$ then $\sigma(Y_1)\subseteq\sigma(Y_2)$  and $\beta(X_1)\subseteq\beta(X_2)$. Hence,
	$\Phi(X_1,Y_1)\le\Phi(X_2,Y_2)$. $L$ is a finite complete lattice
	so by Knaster--Tarski $\mathrm{gfp}(\Phi)$ exists, and can be reached from $\textit{top}$ in at most $|\mathrm{Sh}|+|\mathrm{Pr}|$ rounds.
\end{proof}

To be an LFP model (Def.~\ref{def:skb}), $(X,Y)$ has to satisfy three things:
condition (ii) on rules, condition (i-eq) on shape definitions, and
condition (i-tgt) on target declarations.

\begin{lemma}
\label{lemma:fixed-point-char-sketch}
Every fixed point $(X,Y)$ of $\Phi$
satisfies the conditions (ii) and (i-eq) of the LFP model of Def.~\ref{def:skb}.
\end{lemma}
\begin{proof}
$(X,Y)$ is a fixed point of $\Phi$ iff $X=\sigma(Y)$ and $Y=\beta(X)$. That is, $(X,Y)$ is a fixed point of $\Phi$ iff (ii) and (i-eq) are satisfied by $(X,Y)$.
\end{proof}
We observe that whether (i-tgt) is satisfied by $(X,Y)$ is not guaranteed since in our construction we did not consider their definitions (it is not hard to find a counter-example). We analyze them with next lemma.

\begin{lemma}
\label{lemma:targets-static-sketch}
Consider an arbitrary $X\subseteq\mathrm{Sh}$ and let $\tau$ be a target expression occurring in $\cS$. Then it holds,
$\ \sem\tau_{\beta(X)} = \sem\tau_\cG$. In other words, targets evaluate the same for any set of shapes.
\end{lemma}
\begin{proof}
From our assumptions, we have that $\beta(X)$  can only change atoms $\mathrm{heads}(\cR)$ beyond $\cG$, and these are exactly predicates that do not occur in targets. Hence, at the first step of iteration $\beta(X)$
will drop all target-relevant atoms except the ones occurring in $\cG$.
\end{proof}

Now, we are ready to connect the lemmas.
Let $\textit{Trg}:=\{ s(a) \mid \shtarget s=\tau\in\cS,\ a\in\sem\tau_\cG\}\subseteq\mathrm{Sh}$ be a set of shape atoms obtained from targets.

\begin{lemma}
\label{lemma:lfp-validity-iff-sketch}
It holds,
\[
\cK \text{ is } \mathsf{LFP}\text{-valid} \text{~iff~}  \textit{Trg}\subseteq X^*.
\]
\end{lemma}
\begin{proof}
($\Leftarrow$) By Lemma~\ref{lemma:fixed-point-char-sketch}, $(X^*,Y^*)$ is self-consistent. Then from Lemma~\ref{lemma:targets-static-sketch},
for $\shtarget s=\tau$ and $a\in\sem\tau_{Y^*}$, we have that
 $a\in\sem\tau_\cG$, so $s(a)\in \textit{Trg}\subseteq X^*$.
 That is, targets are satisfied, hence  $\cF$ is an $\mathsf{LFP}$-model.

($\Rightarrow$) Let $(X,Y)$ be any $\mathsf{LFP}$-model. By Lemma~\ref{lemma:fixed-point-char-sketch}, $(X,Y)$ is a fixed point of $\Phi$, and since $\cF=\mathrm{gfp}(\Phi)$ (Lemma~\ref{lemma:phi-monotone-sketch}) is the greatest such fixed point, $X\subseteq X^*$. Then from Lemma~\ref{lemma:targets-static-sketch}, for $s(a)\in \textit{Trg}$: $a\in\sem\tau_\cG=\sem\tau_Y$, and the model satisfies this target, so $s(a)\in X\subseteq X^*$. Hence $\textit{Trg} \subseteq X^*$.
\end{proof}


\smallskip\noindent\emph{Membership.}
By Lemma~\ref{lemma:lfp-validity-iff-sketch}, it is enough to compute
$\cF=(X^*,Y^*)$ and check whether $\textit{Trg}\subseteq X^*$.
Computing $\cF$ takes at most $|\mathrm{Sh}|+|\mathrm{Pr}|$ rounds.
Each round is a Datalog evaluation, which takes polynomial time in data
complexity and exponential time in combined complexity.
The number of rounds is polynomial in the data and at most exponential
in the whole input. Hence, computing $\cF$ is in $\ptime$ in data complexity
and in $\mathsf{ExpTime}$ in combined complexity.
Finally, checking $\textit{Trg}\subseteq X^*$ takes linear time.

Regarding hardness, we obtain lower bounds directly from the lower bounds of Datalog.

\subsection*{GFP semantics}

In this part, we point out the main differences \mbox{w.r.t.} the LFP counterpart.
The main logic of the argument stays the same.

The main definitional change is the $\sigma$ operator. Now, we denote it with
$\sigma^\vee$ and define
\[\sigma^\vee(Y):=\mathrm{gfp}(\delta_Y).\]
Further the monotonic operator becomes
\[
	\Phi^\vee(X,Y):=(\sigma^\vee(Y),\beta(X))
\]
and we want to compute the greatest fix point
\[
	\cF^\vee=(X^*_\vee,Y^*_\vee):=\mathrm{gfp}(\Phi^\vee)
\]

\begin{lemma}
\label{lemma:sigma-vee-monotone-sketch}
	$\sigma^\vee$ is monotone.
\end{lemma}
\begin{proof}
Let
$Z_1:=\sigma^\vee(Y_1)=\mathrm{gfp}(\delta_{Y_1})$.
Since $Z_1$ is a fix point of $\delta_{Y_1}$, it holds
$Z_1=\delta_{Y_1}(Z_1)$.
Further, we observe that
$\delta_Y(Z)$ is monotone in $Y$ as well (more $\mathrm{Pr}$ atoms means more shapes are satisfied, etc.). In particular, for the given $Y_1\subseteq Y_2$,
it holds $\delta_{Y_1}(Z_1)\subseteq \delta_{Y_2}(Z_1)$.
Since, $Z_1=\delta_{Y_1}(Z_1)\subseteq \delta_{Y_2}(Z_1)$,
$Z_1$ is a pre-fixed point of $\delta_{Y_2}$. From Knaster--Tarski,
we have that $\mathrm{gfp}(f)=\bigcup\{Z:Z\subseteq f(Z)\}$.
Thus, it must hold $Z_1\subseteq\mathrm{gfp}(\delta_{Y_2})=\sigma^\vee(Y_2)=Z_2$.
\end{proof}

The rest of the arguments stay the same. In particular,
with $\sigma^\vee$ being monotone, we obtain the monotonicity of $\Phi^\vee$
as in Lemma~\ref{lemma:phi-monotone-sketch}.
Lemmas~\ref{lemma:targets-static-sketch} and~\ref{lemma:lfp-validity-iff-sketch} are specific to the targets (nothing related to changing
$\sigma$) so they hold as well.
Finally, the same reasoning gives the $\mathsf{GFP}$ analogue of Lemma~\ref{lemma:lfp-validity-iff-sketch}, with $X^*_\vee$ replacing $X^*$:
\begin{equation}
\label{eq:gfp-validity-iff-sketch}
\cK \text{ is } \mathsf{GFP}\text{-valid} \text{~iff~} \textit{Trg}\subseteq X^*_\vee.
\end{equation}
The reasoning of the proof can stay the same.

\subsection*{SuMS semantics}

Finally, we observe that GFP-validity and SuMS-validity coincide.

\begin{lemma}
\label{lemma:gfp-sums-coincide}
For a monotone SKB,
$\mathsf{GFP}$-validity and $\mathsf{SuMS}$-validity coincide.
\end{lemma}

\begin{proof}
($\Rightarrow$) Trivially holds since a $\mathsf{GFP}$-model is in particular a $\mathsf{SuMS}$-model. \\
($\Leftarrow$)
{Let $(X,Y)$ be a $\mathsf{SuMS}$-model. Then $X=\delta_Y(X)$, so $X$ is a fixed point of $\delta_Y$, and hence $X\subseteq\mathrm{gfp}(\delta_Y)=\sigma^\vee(Y)$ by Knaster--Tarski. Since also $Y=\beta(X)$, $(X,Y)$ is a pre-fixed point of $\Phi^\vee$, i.e.\ $(X,Y)\le\Phi^\vee(X,Y)$, and since $\mathrm{gfp}(\Phi^\vee)$ dominates every pre-fixed point (not only every fixed point) we get $(X,Y)\le\cF^\vee$.}
Further, for each $\shtarget s=\tau$, $a\in\sem\tau_Y$ we have from Lemma~\ref{lemma:targets-static-sketch}
that $a\in\sem\tau_\cG$, and since $s(a)\in X$ then $s(a) \in X^*_\vee$.
Hence, from~\eqref{eq:gfp-validity-iff-sketch}, $\textit{Trg} \subseteq X^*_\vee$ and thus $\cF^\vee$ is a $\mathsf{GFP}$-model.
\end{proof}

\section{Proofs for Layered SKBs}

In order to prove Theorem~\ref{thm:strafiedSKBs} we generalize the correspondence between stable model semantics and LFP over stratified rule-sets to the shape-aware case. 

An interpretation $\cI$ is a  \emph{shape-aware LFP model} of a stratified rule-set $\cR$ with strata $\Sigma_0, \Sigma_1, \dots, \Sigma_n$ if
\begin{itemize}
\item for each $i\leq n$, $\cI|_{\Sigma_0 \cup \dots \cup \Sigma_{i-1} \cup (\Sigma_i\setminus \sprednames)}$ is the \emph{least} (w.r.t.\ inclusion of sets of ground
 atoms) interpretation $\cI'$ over $\Sigma_0 \cup \dots \cup \Sigma_{i-1} \cup (\Sigma_i\setminus \sprednames)$ 
such that \[\cI'|_{\Sigma_0 \cup \dots \cup \Sigma_{i-1}} = \cI|_{\Sigma_0 \cup \dots \cup \Sigma_{i-1}}\]
and $\cI'$ satisfies each rule in $\ground(\cR, \dom(\cR))$ with a predicate from $\Sigma_i$ in the head;
\item $\cI$ is a model of each rule in $\ground(\cR, \dom(\cR))$ with a shape name in the head; and
\item $\cI$ does not satisfy the body of any denial constraint.
\end{itemize}

For each interpretation $\cD$ over $\sprednames$ there is at most one shape-aware LFP model  $\cI$ of $\cR$ such that $\cI|_\sprednames = \cD$. It can be computed in polynomial time (data complexity) by exhaustively saturating $\cD$ with facts derivable by applications of rules from $\ground(\cR, \dom(\cR))$ with non-shape predicates in the head, stratum by stratum, and checking if the resulting interpretation satisfies each rule in $\ground(\cR, \dom(\cR))$ with a shape predicate in the head.  \shqiponja{what about the denial constraints?}

\begin{lemma} 
\label{lem:stable-lfp}
An interpretation $\cI$ is a shape-aware stable model of a stratified rule-set $\cR$ iff $\cI$ is a shape-aware LFP model of $\cR$.
\end{lemma}
\shqiponja{shape reduct is now defined above. to check  the proof}
\begin{proof}
Let $\cR'$ be the shape reduct of $\cR$ with respect
to $\cI$ as defined in Definition \ref{def:shape-reduct}. 
It is straightforward to see that an interpretation $\cI$ is a shape-aware LFP model of $\cR$ iff $\cI|_{\prednames\setminus\sprednames}$ is an LFP model of the shape reduct $\cR'$. 
Similarly, $\cI$ is a shape-aware stable model of $\cR$ iff $\cI|_{\prednames\setminus\sprednames}$ is a stable model of the shape reduct $\cR'$. 
Because $\cR'$ is stratified, its stable models and LFP models coincide. Hence, the claim of the lemma follows. 
\end{proof}

\noindent \textbf{Proof of Theorem~\ref{thm:strafiedSKBs}:} Every stratified SKB $(\cG,\cR,\cS)$ is layered under the LFP and GFP semantics for schemas. Furthermore, its strata are a poly-time layering of $(\cR,\cS)$.

\begin{proof}
By Lemma~\ref{lem:stable-lfp}, we can use the shape-aware LFP semantics for the rule-set, based on the common stratification $\Sigma_0, \Sigma_1, \dots, \Sigma_n$ for the schema and the rule-set. It follows directly from the definition of the shape-aware LFP semantics for rule-sets and the LFP/GFP semantics for shapes that the result of evaluating each stratum of the schema and the rule-set is uniquely determined by the previous strata and can be computed in $\ptime$ (data complexity). In the presence of rules with shape names in the head, one needs to additionally make sure that these rules are satisfied. This can be done by evaluating all strata first and then checking the constraints. \filip{This could be surely made more detailed, but I am running out of time...}
\end{proof}

\noindent \textbf{Proof of Proposition \ref{prop:layering-undecidable}:} 
\textit{The problem of testing if a given rule-set is layered is undecidable.}
\begin{proof}
We reduce from the problem of deciding for a given stratified rule-set $\cP$  and a predicate $q$, whether there is a set $\cG$ of facts such that at least one fact over $q$ can be derived using $\cP\cup\cG$. This problem is undecidable~\cite[Theorem 38.3]{ABLMP22}, even if $\cP$ uses only binary predicates. Without loss of generality we can assume that $\cG$ is over $\gprednames$ (i.e., $\cG$ is a data graph) and $\cP$ uses only predicates from $\prednames\setminus\gprednames$ in rule heads. 

We reduce the above problem to deciding whether a given rule-set is layered. To this end, we transform $\cP$ and $q$ into a rule-set $\cR$ that is layered if and only if there is no $\cG$  such that an fact over $q$ can be derived from $\cP \cup \cG$.
    
Let $q_1, q_2 \in \prednames\setminus\gprednames$ be fresh binary predicates not occurring in $\cP$, and let 
\[
\cR = \cP\cup
\left\{
\begin{aligned}
q_1(\bar x)&\leftarrow q(\bar x),\neg q_2(\bar x)\;,\\
q_2(\bar x)&\leftarrow q(\bar x),\neg q_1(\bar x)
\end{aligned}
\right\}.
\]
We now show that $\cR$ has a layering if and only if there is no $\cG$ such that a fact over $q$ can be derived from $\cP \cup \cG$.

Assume that there is $\cG$ such that a $q(\bar c)$ can be derived from $\cP\cup \cG$.  That is, $q(\bar{c}) \in \cM$ where $\cM \in \sem{\cP \cup \cG}$ is the unique stable model of $\cP \cup \cG$ (it is unique, because $\cP$ is stratified).
On the other hand,  $\cR \cup \cG$ has at least 2 stable models expanding $\cM$, one containing $q_1(\bar{c})$ and another containing $q_2(\bar{c})$.
Using Lemma~\ref{lem:layering-vs-models} one can easily prove that if a rule-set $\cR$ is layered, then $\cR\cup\cG$ has at most one stable model for each data graph $\cG$ (see the proof of Theorem~\ref{theo:layering-ptime}). Hence, $\cR$ cannot be layered. 


For the other direction, assume that there is no $\cG$ such that a fact over $q$ can be derived from  $\cP \cup \cG$. Then, the two new rules never fire and $\cR \cup \cG$ has at most one stable model: the one of $\cP \cup \cG$. This means that $\cR$ is layered, with a single layer.
%
\end{proof}

\medskip
\noindent \textbf{Proof of Lemma~\ref{lem:layering-vs-models}:}
\textit{
Fix a layered SKB $\cK=(\cG,\cR,\cS)$ and a  layering of $(\cR,\cS)$. If $\cR$ contains no  denial constraints and no rules with shape names in the head, and $\cS$ contains no target declarations,  then each compatible layer decomposition yields a model of $\cK$ and each model of $\cK$ is yielded by a compatible layer decomposition.
}

\begin{proof}
Fix a layering $\Sigma_0, \dots, \Sigma_n$ for $(\cR, \cS)$. For $0\leq i \leq n$, define  
\begin{align*}
\Sigma_{\leq i} & =  \Sigma_0 \cup \ldots \cup \Sigma_i\,, &
\cR_{\leq i} & =  \cR_{0} \cup \ldots \cup \cR_{i}\,, \\
\cS_{\leq i} & =  \cS_{0} \cup \ldots \cup \cS_{i}\,,&
\cG_{\leq i} & =  \cG_{0} \cup \ldots \cup \cG_{i}\,,
\end{align*}
where $\cG_i = \cG|_{\Sigma_{i}}$.

We first prove that each compatible layer decomposition yields a model of $\cK$.

Let $\cJ_0, \cE_0, \dots, \cJ_n, \cE_n$ be a layer decomposition for $(\cG,\cR,\cS)$ and $\Sigma_0, \dots, \Sigma_n$; and let $\cI_j=\cJ_0 \cup \cE_0 \cup \dots \cup \cJ_j \cup \cE_j$ for $0\leq j\leq n$. We need to prove that $\cI_n$ is a model of $\cK$. 

First, let us see that $\cI_n \in\sem{\cG\cup\cR}$.
To this end, we prove by induction on $i$ that $\cI_{i-1} \cup \cJ_i \in \sem{\cG_{\leq i} \cup \cR_{\leq i}}$, taking $\cI_{i-1} = \emptyset$ if $i = 0$. For $i=0$, this amounts to $\cJ_0 \in \sem{\cG|_{\Sigma_0} \cup \cR_{0}}$ which holds by the definition of layer decompositions. In the induction step, we assume that $\cI_{i-1} \cup \cJ_i \in \sem{\cG_{\leq i} \cup \cR_{\leq i}}$ and need to prove that $\cI_{i} \cup \cJ_{i+1} \in \sem{\cG_{\leq i+1} \cup \cR_{\leq i+1}}$. That is, we have to show that $\cI_{i} \cup \cJ_{i+1}$ is a minimal model of the reduct  $\big(\cG_{\leq i+1} \cup \cR_{\leq {i+1}}\big)^{\cI_{i} \cup \cJ_{i+1}}$. 

Because $adom \in \Sigma_0$, we have $\dom(\cG) \cup \dom(\cR) \subseteq \dom(\cG_0)$. It follows that 
\begin{align*}
&\!\!\!\!\!\!\!\! \big(\cG_{\leq i+1} \cup \cR_{\leq {i+1}}\big)^{\cI_{i} \cup \cJ_{i+1}} \\
& = \big(\cG_{\leq i} \cup \cG_{i+1} \cup \cR_{\leq {i}} \cup \cR_{i+1} \big)^{\cI_{i} \cup \cJ_{i+1}} \\
& = \cG_{\leq i} \cup \cG_{i+1} \cup \big(\cR_{\leq {i}})^{\cI_{i-1} \cup \cJ_{i}} \cup \big(\cR_{i+1} \big)^{\cI_{i} \cup \cJ_{i+1}} \\
& = \big(\cG_{\leq i} \cup \cR_{\leq {i}}\big)^{\cI_{i-1} \cup \cJ_{i}} \cup \cG_{i+1} \cup \big(\cR_{i+1} \big)^{\cI_{i} \cup \cJ_{i+1}} 
\end{align*}

Let us first check that  $(\cI_{i} \cup \cJ_{i+1})|_{\prednames\setminus\sprednames}$ is a model of $(\cG_{\leq i+1} \cup \cR_{\leq {i+1}})^{\cI_{i} \cup \cJ_{i+1}}$. 
Note that 
\[(\cI_{i} \cup \cJ_{i+1})|_{\prednames\setminus\sprednames} = (\cI_{i-1} \cup \cJ_i)|_{\prednames\setminus\sprednames}\cup \cJ_{i+1}\,\]
because $\cE_{i+1} \subseteq \shapenames$.
%
Moreover, since by induction \[\cI_{i-1} \cup \cJ_i \in \sem{\cG|_{\Sigma_{\leq i}} \cup \cR_{\leq i}}\,,\] 
we know that $(\cI_{i-1} \cup \cJ_i)|_{\prednames\setminus\sprednames}$ is a (minimal) model of $(\cG_{\leq i} \cup \cR_{\leq {i}})^{\cI_{i-1} \cup \cJ_{i}}$.
Because  $(\cI_i \cup \cJ_{i+1})|_{\prednames\setminus\sprednames}$ agrees with $(\cI_{i-1} \cup \cJ_i)_{\prednames\setminus\sprednames}$ over $\Sigma_{\leq i} \setminus \shapenames$, it is also a model of $(\cG_{\leq i} \cup \cR_{\leq {i}})^{\cI_{i-1} \cup \cJ_{i}}$.
By the definition of layer decompositions,  \[\cI_i \cup \cJ_{i+1} \in \sem{\cI_{i} \cup \cG_{i+1} \cup \cR_{i+1}}\,,\] 
which means that 
$(\cI_i \cup \cJ_{i+1})|_{\prednames \setminus \shapenames}$ is a (minimal) model of 
$(\cI_{i} \cup \cG_{i+1} \cup \cR_{i+1})^{\cI_{i} \cup \cJ_{i+1}} = \cI_{i}|_{\prednames\setminus\sprednames} \cup \cG_{i+1} \cup (\cR_{i+1})^{\cI_{i} \cup \cJ_{i+1}}$, which covers all the remaining rules of $(\cG_{\leq i+1} \cup \cR_{\leq {i+1}})^{\cI_{i} \cup \cJ_{i+1}}$. Thus we have proved that $(\cI_i \cup \cJ_{i+1})|_{\prednames \setminus \shapenames}$ is a model of $(\cG_{\leq i+1} \cup \cR_{\leq {i+1}})^{\cI_{i} \cup \cJ_{i+1}}$.

To see that $(\cI_{i} \cup \cJ_{i+1})|_{\prednames\setminus\sprednames}$ is minimal, suppose that its proper subset $\cM$ is a model of $(\cG_{\leq i+1} \cup \cR_{\leq {i+1}})^{\cI_{i} \cup \cJ_{i+1}}$ as well. If $\cI_i|_{\prednames\setminus\sprednames} \subseteq \cM$, then $\cM$ is a model of  $(\cI_{i} \cup \cG_{i+1} \cup \cR_{i+1})^{\cI_{i} \cup \cJ_{i+1}}$ which contradicts the minimality of  $(\cI_{i} \cup \cJ_{i+1})|_{\prednames\setminus\sprednames}$ among the models of $(\cI_{i} \cup \cG_{i+1} \cup \cR_{i+1})^{\cI_{i} \cup \cJ_{i+1}}$. Otherwise, $\cM|_{\Sigma_{\leq i}}$ is a proper subset of $\cI_i|_{\prednames\setminus\sprednames} = (\cI_{i-1} \cup \cJ_i)|_{\prednames\setminus\sprednames}$ and a model of $(\cG_{\leq i} \cup \cR_{\leq {i}})^{\cI_{i-1} \cup \cJ_{i}} \subseteq (\cG_{\leq i+1} \cup \cR_{\leq {i+1}})^{\cI_{i} \cup \cJ_{i+1}}$, which contradicts the minimality of $(\cI_{i-1} \cup \cJ_i)|_{\prednames\setminus\gprednames}$ among the models of $(\cG_{\leq i} \cup \cR_{\leq {i}})^{\cI_{i-1} \cup \cJ_{i}}$. Hence, $\cM$ cannot exist, which proves the minimality of $(\cI_i \cup \cJ_{i+1})|_{\prednames \setminus \shapenames}$ among the models of $(\cG_{\leq i+1} \cup \cR_{\leq {i+1}})^{\cI_{i} \cup \cJ_{i+1}}$. This completes the inductive step. We have thus proved that $\cI_n\in \sem{\cG\cup\cR}$.

\medskip
Next, we check that $\cI_n|_{ \gprednames \cup \sprednames}\in \sem{\cS}_{\mathsf{X}}$ for each $\mathsf{X} \in \{\mathsf{SuMS},\mathsf{LFP}, \mathsf{GFP}\}$. For each $i = 0,\ldots,n$, define 
\[\cH_i := \cI_{i-1}|_{\gprednames\cup\shapenames}\cup\cJ_i|_{\gprednames} \cup \cE_i\]
and
\[\hat{\cH}_i := \cI_{i-1}|_{\gprednames\cup\shapenames_{\cS_i}}\cup\cJ_i|_{\gprednames} \cup \cE_i\;,\]
taking $\cI_{i-1} = \emptyset$ if $i=0$. We will prove by induction on $i$ that $\cH_i \in \sem{\cS_{\leq i}}_{\mathsf{X}}$ for every $i = 1,\ldots,n$.

If $i = 0$, we have by definition of layer decompositions that $\cJ_0|_{\gprednames} \cup \cE_0 \in \sem{\cS_0}_{\mathsf{X}}$, which is exactly what we need to prove. For the induction, now assume that 
$\cH_i \in \sem{\cS_{\leq i}}_{\mathsf{X}}$ and we need to prove $\cH_{i+1} \in \sem{\cS_{\leq {i+1}}}_{\mathsf{X}}$.

We know by definition of layer decompositions that $\cH_{i+1} = \cI_{i}|_{\gprednames\cup\shapenames}\cup\cJ_{i+1}|_{\gprednames} \cup \cE_{i+1} \in \sem{\cS_{i+1}}_{\mathsf{X}}$, where $\cI_{i} = \cI_{i-1} \cup \cJ_i \cup \cE_i$. We have
\begin{eqnarray*}
   \cH_{i+1}   &=& (\cI_{i-1} \cup \cJ_i \cup \cE_i)|_{\gprednames\cup\shapenames}\cup\cJ_{i+1}|_{\gprednames} \cup \cE_{i+1}  \\
     &=& \cI_{i-1}|_{\gprednames\cup\shapenames} \cup \cJ_i|_{\gprednames} \cup \cE_i \cup\cJ_{i+1}|_{\gprednames} \cup \cE_{i+1}\\
     &=& \cH_i \cup \cJ_{i+1}|_{\gprednames} \cup \cE_{i+1}
\end{eqnarray*}
Furthermore, since $adom \in \Sigma_0$, the domains of all $\cI_i, \cJ_i$, and $\cE_i$ are the same. 
So we have 
\begin{itemize}
\item $\cH_{i+1} \cap \Sigma_{i+1} = \cJ_{i+1}|_\gprednames \cup \cE_{i+1}$ and
\item $\cH_{i+1} \cap \Sigma_{\leq i} = \cH_{i}$
\end{itemize}
The rest of the proof differs for $\mathsf{X}=\mathsf{SuMS}$, $\mathsf{X}=\mathsf{LFP}$, and $\mathsf{X}=\mathsf{GFP}$.

\medskip

Let us start from $\mathsf{X}=\mathsf{SuMS}$. 
Since, by induction, $\cH_i \in \sem{\cS_{\leq i}}_{\mathsf{SuMS}}$, since the domains of $\cH_i$ and its superset 
$\cH_{i+1}$ are the same, and since $\cH_{i+1}$ does not add facts to $\cH_i$ with predicates in $\cS_{\leq i}$, 
we have that $\cH_{i+1}$ also satisfies $\cS_{\leq i}$ under $\mathsf{SuMS}$. 
By definition of layer decompositions, we know that $\hat{\cH}_{i+1} \in \sem{\cS_{i+1}}_{\mathsf{SuMS}}$ and therefore also $\cH_{i+1} \in \sem{\cS_{i+1}}_{\mathsf{SuMS}}$. This means that $\cH_{i+1} \in \sem{\cS_{\leq i} \cup \cS_{i+1}}_{\mathsf{SuMS}} = \sem{\cS_{\leq i+1}}_{\mathsf{SuMS}}$.

\bigskip

Next, we consider $\mathsf{X}=\mathsf{LFP}$.
Since, by induction, $\cH_i \in \sem{\cS_{\leq i}}_{\mathsf{LFP}}$, since the domains of $\cH_i$ and its superset 
$\cH_{i+1}$ are the same, and since $\cH_{i+1}$ does not add facts to $\cH_i$ with predicates in $\cS_{\leq i}$, we have that $\cH_{i+1}$ satisfies all the rules of $\cS_{\leq i}$. Furthermore, $\cH_{i+1}$ satisfies all the rules of $\cS_{i+1}$, because $\hat{\cH}_{i+1} \in \sem{\cS_{i+1}}_\mathsf{LFP}$. It therefore satisfies all the rules of $\cS_{\leq i+1}$.

Next, we need to show minimality of $\cH_{i+1}$ \mbox{w.r.t.} a stratification of $\cS_{\leq i+1}$. We note that there exists a stratification $\Gamma_0,\ldots,\Gamma_m$ of $\cS_{\leq i+1}$ that is a refinement of $\Sigma_0,\ldots,\Sigma_{i+1}$. This is because, in the dependency graph of $\cS_{\leq i+1}$, the sets $\Sigma_k$ contain strongly connected components entirely or not at all. So we take such a stratification $\Gamma_0,\ldots,\Gamma_m$ of $\cS_{\leq i+1}$ that is a refinement of $\Sigma_0,\ldots,\Sigma_{i+1}$. This means that $\cH_{i} = \cH_{i+1}|_{\gprednames\cup \Gamma_0 \cup \dots \cup \Gamma_{\ell}}$ for some $\ell < m$.

To show minimality, we need to show for every $j$ that $\cD_j := \cH_{i+1}|_{\gprednames\cup \Gamma_{\leq j}}$ is the smallest decorated data graph $\cD'$ over $\gprednames \cup \Gamma_{\leq j}$  such that
\begin{itemize}
\item $\cD_j|_{\gprednames \cup \Gamma_{\leq j-1}} = \cD'|_{\gprednames \cup \Gamma_{\leq j-1}}$ and
\item $\cD'$ satisfies the set of shape declarations $\shdef{s} \!=\! \varphi$ in $\cS$ with $s \in \Gamma_j$.
\end{itemize}
So, towards a contradiction assume that, for some $j$, there is a smaller such model $\cM$ (and assume that $j$ is minimal with this property). If $j \leq \ell$, then the same model $\cM$ shows that $\cH_{i} \notin \sem{\cS_{\leq i}}_{\mathsf{LFP}}$ (using the stratification $\Gamma_0,\ldots,\Gamma_\ell$ of $\cS_{\leq i}$), which contradicts our induction hypothesis.

If $j > \ell$, then the same smaller model $\cM$ shows this time that $\hat{\cH}_{i+1} \notin \sem{\cS_{i+1}}_{\mathsf{LFP}}$. The reason is that, by definition of LFP, every shape in $\shapenames_{\cS_{i+1}} \setminus \dshapenames_{\cS_{i+1}}$ is in every model of $\cS_{i+1}$. (Each such shape is in $\Gamma$ in the definition of LFP conformance for stratified schemas.)



For $\mathsf{X}=\mathsf{GFP}$ the argument is similar as for $\mathsf{LFP}$, but we need to replace minimality with maximality and smaller with larger, respectively.

This completes the proof of the first claim of the lemma.

\medskip
We now move to the second claim. Let $\cI$ be a model of $\cK$ and let $\cJ_i=\cI|_{\Sigma_i\setminus\sprednames}$, $\cE_i=\cI|_{\Sigma_i\cap\sprednames}$, and $\cI_i=\cJ_0\cup\cE_0\cup \dots \cup \cJ_i\cup\cE_i$ for $0\leq i \leq n$. Because $adom\in\Sigma_0$, $\dom(\cI) = \dom(\cJ_0) = \dom(\cI_i)$ for all $0\leq i \leq n$.
We prove that $\cJ_0,\cE_0, \dots, \cJ_n,\cE_n$ is a compatible decomposition. 

Let us first see that 
\[\cJ_0\in\sem{\cG_0\cup\cR_0} \quad \text{and} \quad  \cI_{i-1} \cup \cJ_i \in \sem{\cI_{i-1} \cup \cG_i \cup \cR_i}\]
for all $0 < i \leq n$. 

We need to show that $\cJ_0|_{\prednames\setminus\sprednames}$ is a minimal model of $(\cG_0 \cup \cR_0)^{\cJ_0}$. We know that $\cI|_{\prednames\setminus\sprednames}$ is a minimal model of
\begin{align*}
(\cG\cup\cR)^{\cI} & = (\cG_0 \cup \cR_0)^\cI \cup (\cG\setminus\cG_0)^\cI \cup (\cR\setminus\cR_0)^\cI = \\
&= (\cG_0 \cup \cR_0)^{\cJ_0} \cup (\cG\setminus\cG_0)^\cI \cup (\cR\setminus\cR_0)^\cI
\end{align*}
Because $(\cG_0 \cup \cR_0)^{\cJ_0}$ is over $\Sigma_0\setminus\sprednames$, and $\cJ_0|_{\prednames\setminus\sprednames}$ agrees with $\cI|_{\prednames\setminus\sprednames}$ over $\Sigma_0\setminus\sprednames$, it follows that $\cJ_0|_{\prednames\setminus\sprednames}$ is a model of $(\cG_0 \cup \cR_0)^{\cJ_0}$. Suppose that a proper subset $\cM$ of $\cJ_0|_{\prednames\setminus\sprednames}$ is a model of $(\cG_0 \cup \cR_0)^{\cJ_0}$. Then, $\cI|_{\prednames\setminus\sprednames} \setminus \cJ_0|_{\prednames\setminus\sprednames} \cup \cM$ is a model of $(\cG\cup\cR)^{\cI}$, because removing facts over $\Sigma_0$ does not invalidate rules in $(\cG\setminus\cG_0)^\cI \cup (\cR\setminus\cR_0)^\cI$ as they have no predicates from $\Sigma_0$ in heads. This contradicts the minimality of $\cI|_{\prednames\setminus\sprednames}$. Hence, 
$\cJ_0|_{\prednames\setminus\sprednames}$ is a minimal model of $(\cG_0 \cup \cR_0)^{\cJ_0}$, indeed.

Next, we prove for $0< i \leq n$ that $(\cI_{i-1} \cup \cJ_i)|_{\prednames\setminus\sprednames}$ is a minimal model of \[(\cI_{i-1} \cup  \cG_i \cup \cR_i)^{\cI_{i-1} \cup \cJ_i} = \cI_{i-1}|_{\prednames\setminus\sprednames} \cup  (\cG_i \cup \cR_i)^{\cI_{i-1} \cup \cJ_i}\,.\]
We know that $\cI|_{\prednames\setminus\sprednames}$ is a minimal model of 
\begin{align*}
(\cG\cup\cR)^{\cI} & = (\cG_i \cup \cR_i)^\cI \cup (\cG\setminus\cG_i)^\cI \cup (\cR\setminus\cR_i)^\cI = \\
&= (\cG_i \cup \cR_i)^{\cI_{i-1} \cup \cJ_i} \cup (\cG\setminus\cG_i)^\cI \cup (\cR\setminus\cR_i)^\cI.
\end{align*}
Because $(\cG_i \cup \cR_i)^{\cI_{i-1} \cup \cJ_i}$ is over signature $\Sigma_{\leq i} \setminus\sprednames$ and $(\cI_{i-1} \cup \cJ_i)|_{\prednames\setminus\sprednames}$ agrees with $\cI|_{\prednames\setminus\sprednames}$ over $\Sigma_{\leq i}\setminus\sprednames$,  
$(\cI_{i-1} \cup \cJ_i)|_{\prednames\setminus\sprednames}$ is a model of $(\cG_i \cup \cR_i)^{\cI_{i-1} \cup \cJ_i}$. 
Then obviously it is also a model of 
$\cI_{i-1}|_{\prednames\setminus\sprednames}\cup (\cG_i \cup \cR_i)^{\cI_{i-1} \cup \cJ_i}$.
Suppose that a proper subset of $(\cI_{i-1} \cup \cJ_i)|_{\prednames\setminus\sprednames}$ is a model of $\cI_{i-1}|_{\prednames\setminus\sprednames}\cup (\cG_i \cup \cR_i)^{\cI_{i-1} \cup \cJ_i}$. Because the subset must include $\cI_{i-1}|_{\prednames\setminus\sprednames}$, there is a proper subset $\cM$ of $\cJ_i|_{\prednames\setminus\sprednames}$ such that $\cI_{i-1}|_{\prednames\setminus\sprednames} \cup \cM$ is a model of $\cI_{i-1}|_{\prednames\setminus\sprednames}\cup (\cG_i \cup \cR_i)^{\cI_{i-1} \cup \cJ_i}$. 
Then, $\cI|_{\prednames\setminus\sprednames} \setminus \cJ_i|_{\prednames\setminus\sprednames} \cup \cM$ is a model of $(\cG\cup\cR)^{\cI}$, because removing facts over $\Sigma_i$ does not invalidate rules in $(\cG\setminus\cG_i)^\cI \cup (\cR\setminus\cR_i)^\cI$ as they have no predicates from $\Sigma_i$ in heads. This contradicts the minimality of $\cI|_{\prednames\setminus\sprednames}$. Hence, 
$(\cI_{i-1} \cup \cJ_i)|_{\prednames\setminus\sprednames}$ is a minimal model of $(\cI_{i-1} \cup  \cG_i \cup \cR_i)^{\cI_{i-1} \cup \cJ_i}$, indeed.

\medskip

Next, for each $\mathsf{X} \in \{\mathsf{SuMS},\mathsf{LFP}, \mathsf{GFP}\}$, we show  \[\cJ_0|_{\gprednames} \cup \cE_0 \in \sem{\cS_0}_\mathsf{X}\] 
and \[\cI_{i-1}|_{\gprednames\cup\shapenames_{\cS_i}}\cup\cJ_i|_{\gprednames} \cup \cE_i \in \sem{\cS_i}_\mathsf{X}\]
for all $0 < i \leq n$. Note that both conditions simplify to 
\[\hat \cI_i \in \sem{\cS_i}_\textsf{X}\,,\] for $\hat \cI_i = \cI_i|_{\gprednames\cup\sprednames_{\cS_i}}$ and
$0 \leq i \leq n$. 
The rest of the proof differs for $\mathsf{X}=\mathsf{SuMS}$, $\mathsf{X}=\mathsf{LFP}$, and $\mathsf{X}=\mathsf{GFP}$.

Suppose first that $\mathsf{X}=\mathsf{SuMS}$. We know that $\cI \in \sem{\cS}_\mathsf{SuMS}$. This means that $\sem{s}_\cI = \sem{\varphi}_\cI$ for each shape declaration $\shdef{s}\!=\!\varphi$ in $\cS$. Suppose that this shape declaration belongs to $\cS_i$. Then, $s\in\Sigma_i$ and all predicates in $\varphi$ belong to $\Sigma_{\leq i}$. It follows that $\sem{s}_{\hat\cI_i}= \sem{\varphi}_{\hat\cI_i}$. This means that $\hat\cI_i \in \sem{\cS_i}_\mathsf{SuMS}$.

Next, consider $\mathsf{X}=\mathsf{LFP}$. We know that $\cI \in \sem{\cS}_\mathsf{LFP}$. Consider an arbitrary $i \in \{0,\ldots,n\}$. We need to show that $\hat\cI_i \in \sem{\cS_i}_{\mathsf{LFP}}$. As in the 
$\mathsf{SuMS}$ case, for each shape declaration $\shdef{s}\!=\!\varphi$ in $\cS_i$, \[\sem{s}_{\hat \cI_i} = \sem{s}_{\cI} = \sem{\varphi}_{\cI} = \sem{\varphi}_{\hat \cI_i}\,.\]

We now show that each $\hat{\cI}_i$ also satisfies the minimality conditions required for being in $\sem{\cS_i}_\mathsf{LFP}$.
As argued earlier in the proof, we can take a stratification $\Gamma_0,\ldots,\Gamma_m$ of $\cS$ that is a refinement of $\Sigma_0,\ldots,\Sigma_{n}$.We then have \[\Sigma_i = \Gamma_{\ell_i} \cup \Gamma_{\ell_i+1} \cup \dots \cup \Gamma_{k_i}\] for $0\leq i \leq n$, with $\ell_0=0$, $\ell_i=k_{i-1}+1$ for $0<i\leq n$, and $k_n=m$ 

For each $0\leq j \leq m$, let $\hat\Gamma_j$ be the set of predicates from $\Gamma_0\cup\dots\cup\Gamma_{j-1}$ that are used in the definitions of shapes from $\Gamma_j$, along with the $adom$ predicate. 
Let $F_j$ be the operator that, given a decorated data graph $\cD$ 
over $\hat\Gamma_j$, returns the least among decorated data graphs $\cD'$ over $\hat\Gamma_ j\cup \Gamma_j$ with $\dom(\cD') \subseteq \dom(\cD)$ such that $\cD\subseteq \cD'$
and 
$\sem{s}_{\cD'} = \sem{\varphi}_{\cD'}$ for each shape declaration $\shdef{s}\!=\!\varphi$ with $s\in\Gamma_i$. 

For each decorated data graph $\cD$, we have 
\[\cD|_{\gprednames\cup\sprednames_{\cS}} \in\sem{\cS}_\mathsf{LFP} \iff \cD|_{\prednames_{\cS}\cup\{adom\}} = \cD_0 \cup \dots \cup \cD_m\] 
with $\cD_0 = F_0\big(\cD|_{\hat\Gamma_0}\big)$ and $\cD_j=F_j\big((\cD_0 \cup \dots \cup \cD_{j-1})|_{\hat \Gamma_j}\big)$ for $0<j\leq m$.
Similarly, for $0\leq i \leq n$, for each decorated data graph $\cD'$, we have 
\[\cD' |_{\gprednames\cup\sprednames_{\cS_i}} \in\sem{\cS_i}_\mathsf{LFP} \iff \cD'|_{\prednames_{\cS_i}\cup\{adom\}} = \cD'_{\ell_i} \cup \dots \cup \cD'_{k_i}\] 
with $\cD'_{\ell_i} = F_\ell\big(\cD'|_{\hat\Gamma_{\ell_i}}\big)$ and $\cD'_j=F_j\big((\cD'_{\ell_i} \cup \dots \cup \cD'_{j-1})|_{\hat \Gamma_i}\big)$ for $\ell_i < j \leq k_i$.

Hence, it suffices to show for $0\leq i \leq n$ that 
\[
\hat\cI_i|_{\prednames_{\cS_i}\cup\{adom\}} =  \cF'_{\ell_i} \cup \dots \cup \cF'_{k_i}\]
where $\cF'_{\ell_i} = F_{\ell_i}\big(\hat\cI_i|_{\hat\Gamma_\ell}\big)$ and $\cF'_j=F_j\big((\cF'_{\ell_i} \cup \dots \cup \cF'_{j-1})|_{\hat \Gamma_j}\big)$ for $\ell_i <j \leq k_i$.

Let $\cF_0 = F_0\big(\cI|_{\hat\Gamma_0}\big)$ and $\cF_j=F_j\big((\cF_0 \cup \dots \cup \cF_{j-1})|_{\hat \Gamma_j}\big)$ for $0<j \leq n$. 
Then $\cF_j = \cI|_{\hat\Gamma_j \cup \Gamma_j}$.
We have 
\[
\hat\cI_i|_{\hat\Gamma_{\ell_i}} \! = \big(\cI_i|_{\gprednames\cup\sprednames_{\cS_i}}\big)|_{\hat\Gamma_{\ell_i}}\! =  \cI_i|_{\hat\Gamma_{\ell_i}} \! =  \big(\cI|_{\Sigma_{\leq i}}\big)_{\hat\Gamma_{\ell_i}} \! =\cI|_{_{\hat\Gamma_{\ell_i}}}.
\]
Moreover, $\cI|_{\hat\Gamma_{\ell_i}} \! = (\cF_0 \cup \dots \cup\cF_{\ell_i-1})_{\hat\Gamma_{\ell_i}}$, because $\hat\Gamma_{\ell_i} \subseteq \Gamma_0 \cup \dots \cup \Gamma_{\ell_i-1}$. Hence, $\hat\cI_i|_{\hat\Gamma_{\ell_i}}=(\cF_0 \cup \dots \cup\cF_{\ell_i-1})_{\hat\Gamma_{\ell_i}}$. In consequence, 
\[
\cF'_{\ell_i} = F_{\ell_i}\big(\hat\cI_i|_{\hat\Gamma_\ell}\big) = F_{\ell_i}\big((\cF_0 \cup \dots \cup\cF_{\ell_i-1})_{\hat\Gamma_{\ell_i}}\big) = \cF_{\ell_i}\,.
\]
It follows immediately that $\cF'_j = \cF_j$ for $\ell_i \leq j \leq k_i$. We then have 
\begin{align*}
\hat\cI_i|_{\prednames_{\cS_i}\cup\{adom\}} & = 
\hat\cI_i|_{\hat \Gamma_{\ell_i} \cup \Gamma_{\ell_i} \cup \dots \cup \hat \Gamma_{k_i} \cup \Gamma_{k_i}
} = \\
& = 
\hat\cI_i|_{\hat \Gamma_{\ell_i} \cup \Gamma_{\ell_i}}  \cup \dots \cup \hat\cI_i|_{\hat \Gamma_{k_i} \cup \Gamma_{k_i}
} = \\
& = 
\cI|_{\hat \Gamma_{\ell_i} \cup \Gamma_{\ell_i}}  \cup \dots \cup \cI|_{\hat \Gamma_{k_i} \cup \Gamma_{k_i}
} = \\
& =
\cF_{\ell_i} \cup \dots \cup \cF_{k_i} = \\
& =
\cF'_{\ell_i} \cup \dots \cup \cF'_{k_i}\,.
\end{align*}
This completes the proof for 
$\mathsf{X}=\mathsf{LFP}$. 

For $\mathsf{X}=\mathsf{GFP}$ the argument is enetirely analogous, the only difference being that in the definition of the operator $F_j$, `least' is replaced with `greatest'. This completes the proof of the second claim of the lemma.
\end{proof}

\noindent \textbf{Proof of Lemma~\ref{lem:filters}:} \textit{
Let $(\cG,\cR,\cS)$ be an SKB, $\cR'$  the set of rules from $\cR$ with non-shape predicates in heads, and $\cS'$ the set of shape  declarations from $\cS$. An interpretation $\cI$ is a model of $(\cG,\cR,\cS)$ iff $\cI$ is a model of $(\cG,\cR',\cS')$  and satisfies each rule from $\cR\setminus\cR'$ and $\cI|_{\gprednames\cup\sprednames}$ satisfies each target declaration from $\cS$.
}
\begin{proof}
By definition, an interpretation $\cI$ is a model of $\cK = (\cG,\cR,\cS)$ iff $\cI|_{\gprednames\cup\sprednames} \in \sem{\cS}$ and $\cI|_{\prednames\setminus\sprednames}$ is a minimal model of the reduct $(\cR\cup\cG)^\cI$. Under all three semantics of schemas (SMS, LFP, and GFP), the first condition is clearly equivalent to the conjunction of $\cI|_{\gprednames\cup\sprednames} \in \sem{\cS'}$ and $\cI|_{\gprednames\cup\sprednames}$ satisfying all target constraints in $\cS$. 

It remains to see that the second condition is equivalent to  $\cI|_{\prednames\setminus\sprednames}$ being a minimal model of the reduct $(\cR'\cup\cG)^\cI$ and $\cI$ satisfying all rules in $\cR \setminus \cR'$. Note that by the definition of shape-aware reducts, $(\cR\cup\cG)^\cI = (\cR'\cup\cG)^\cI \cup (\cR \setminus \cR')^\cI$ and  $\cI|_{\prednames\setminus\sprednames}$ being a model of $(\cR \setminus \cR')^\cI$ is equivalent to $\cI$ satisfying all rules in $\cR \setminus \cR'$. 

Suppose that $\cI|_{\prednames\setminus\sprednames}$ is a minimal model of $(\cR\cup\cG)^\cI$. Then, $\cI|_{\prednames\setminus\sprednames}$ is a model of $(\cR'\cup\cG)^\cI$ and $\cI$ satisfies all rules in $\cR \setminus \cR'$. Is $\cI|_{\prednames\setminus\sprednames}$ a minimal model of $(\cR'\cup\cG)^\cI$? Suppose that some strict subset $\cJ$ of $\cI|_{\prednames\setminus\sprednames}$ is a model of $(\cR'\cup\cG)^\cI$. Then, $\cJ$ is also a model of $(\cR'\cup\cG)^\cI \cup (\cR \setminus \cR')^\cI$, because $(\cR \setminus \cR')^\cI$ consists of denial constraints only, and those are not broken by removing facts. This contradicts the minimality of $\cI|_{\prednames\setminus\sprednames}$ among models of $(\cR'\cup\cG)^\cI \cup (\cR \setminus \cR')^\cI$, which means that such $\cJ$ cannot exist. 

Conversely, suppose that $\cI|_{\prednames\setminus\sprednames}$ is a minimal model of $(\cR'\cup\cG)^\cI$ and $\cI$ satisfies all rules in $\cR \setminus \cR'$. Then, 
$\cI|_{\prednames\setminus\sprednames}$ is a model of $(\cR'\cup\cG)^\cI \cup (\cR \setminus \cR')^\cI$. Is it minimal? Suppose that a proper subset $\cJ$ of $\cI|_{\prednames\setminus\sprednames}$ is a model of $(\cR'\cup\cG)^\cI \cup (\cR \setminus \cR')^\cI$. Then obviously $\cJ$ is a model of $(\cR'\cup\cG)^\cI$, which contradicts the minimality of $\cI|_{\prednames\setminus\sprednames}$ among models of $(\cR'\cup\cG)^\cI$. Hence, such $\cJ$ cannot exist. This completes the proof. 
\end{proof}

\noindent \textbf{Proof of Theorem~\ref{theo:layering-ptime}:} \textit{
Assume that $(\cR,\cS)$ has a poly-time layering. Then, for every data graph $\cG$, the SKB $(\cG, \cR,\cS)$ has at most one model, and there is a polynomial-time algorithm that inputs $\cG$ and constructs the model of $(\cG, \cR,\cS)$ if it exists.}
\begin{proof}
Let $\Sigma_0, \dots, \Sigma_n$ be a layering of $(\cR,\cS)$. The definition of layering directly ensures that there is at most one  compatible layer decomposition $\cJ_0, \cE_0, \dots, \cJ_n, \cE_n$ and the interpretations constituting it  can be computed one by one in polynomial time (data complexity). If we fail to find the next interpretation, no compatible decomposition exists. By Lemma~\ref{lem:layering-vs-models}, if $\cJ_0, \cE_0, \dots, \cJ_n, \cE_n$ exists, then it yields a model $\cI$ of the SKB $(\cG,\cR',\cS')$. By Lemma~\ref{lem:filters}, it suffices to check if $\cI$ satisfies all rules from $\cR\setminus\cR_0$ and $\cI|_{\gprednames\cup\sprednames}$ satisfies all target declarations from $\cS$. If so, we return $\cI$ and otherwise we report that there is no model. The algorithm is correct in the sense that if it returns an interpretation, it is indeed a model of $\cK$. Let us see that the algorithm is also complete. Suppose that $\cK$ has a model $\cI$. Then, $\cI$ is yielded by some compatible layer decomposition of $\cK$. But because $\cK$ is layered, it admits at most one compatible layer decomposition. The algorithm above finds this decomposition and returns $\cI$. Because the algorithm is deterministic, this also proves that $\cK$ has at most one model.
\end{proof}

\fi

\end{document}